\documentclass{article}

\usepackage{arxiv}

\usepackage[utf8]{inputenc} 
\usepackage[T1]{fontenc}    
\usepackage[hidelinks]{hyperref}       
\usepackage{url}            
\usepackage{booktabs}       
\usepackage{amsfonts}       
\usepackage{amssymb}        
\usepackage{xcolor}         
\usepackage{array}          
\usepackage{listings}       
\usepackage{tcolorbox}      
\tcbuselibrary{listings,breakable,skins}
\newtcblisting[auto counter]{paperlisting}[3][]{
  enhanced,
  breakable,
  listing only,
  colback=orange!4,
  colframe=orange!85!black,
  colbacktitle=orange!85!black,
  coltitle=white,
  fonttitle=\bfseries\large,
  title={Listing~\thetcbcounter: #3},
  label={#2},
  arc=2mm,
  outer arc=2mm,
  boxrule=0.9pt,
  left=4mm,
  right=4mm,
  top=2.5mm,
  bottom=2.5mm,
  before skip=8pt,
  after skip=8pt,
  listing options={
    basicstyle=\ttfamily\footnotesize,
    breaklines=true,
    breakatwhitespace=true,
    columns=fullflexible,
    keepspaces=true,
    showstringspaces=false,
    #1
  }
}
\usepackage{nicefrac}       
\usepackage{microtype}      
\usepackage{graphicx}
\usepackage{algorithm}
\usepackage{algorithmic}
\usepackage{placeins}
\usepackage{natbib}
\usepackage{doi}

\title{Evidence-Guided Scientific Agents for Molecular Photophysics}
\date{July 29, 2026}

\author{
Kuo-cheng Wu$^{1,2,\dagger,\ddagger}$,
Zexin Wei$^{3,\dagger}$,
Zijie Qiu$^{2}$,
Tan Lee$^{2}$,
Shuquan Ye$^{1,*}$,
Zhihui Wang$^{3}$\\[2mm]
$^{1}$Shenzhen Loop Area Institute, Shenzhen, China.\\
$^{2}$The Chinese University of Hong Kong (ShenZhen), Shenzhen, China.\\
$^{3}$Dalian University of Technology, Dalian, China.
}

\renewcommand{\shorttitle}{Evidence-Guided Scientific Agents}

\hypersetup{
  pdftitle={Evidence-Guided Scientific Agents for Molecular Photophysics},
  pdfsubject={Molecular photophysics and scientific agents},
  pdfauthor={Kuo-cheng Wu, Zexin Wei, Zijie Qiu, Tan Lee, Shuquan Ye, Zhihui Wang},
  pdfkeywords={molecular photophysics, scientific agents, mechanism ranking, evidence calibration},
}

\begin{document}
\maketitle

\begingroup
\renewcommand{\thefootnote}{\fnsymbol{footnote}}
\footnotetext[2]{These authors contributed equally to this work.}
\footnotetext[3]{Work done during an internship at Shenzhen Loop Area Institute.}
\footnotetext[1]{Corresponding author}
\endgroup

\begin{abstract}
	LLM agents are increasingly used to explain molecular behavior, but they are typically judged on whether their predictions match reference answers, not on whether their evidence supports them. We study this gap in molecular photophysics, where multiple mechanisms often coexist and a structural motif can make a mechanism plausible without establishing it. We introduce \textbf{PhotoMechBench}, 120 human-verified cases in which a system receives only a SMILES string, ranks three of 11 mechanism families, and justifies each with evidence. Mechanism recovery is scored against source-reported annotations, evidence support with mechanism-specific criteria (\textbf{MechRubric}), and both jointly with \textbf{ES-nDCG@3}. Neither chemistry-specialized models nor tool-augmented LLMs reliably outperform direct reasoning. We propose \textbf{MechCAL}, a planner-centered multi-agent loop that targets evidence gaps, collects structural and computational evidence, and audits each claim. Across three backbones, MechCAL improves ES-nDCG@3 by 40.4\%--77.8\% and Recall@3 by 31.1\%--44.4\% over direct reasoning.
\end{abstract}


\section{Introduction}
\begin{figure}[!htbp]
\centering
\IfFileExists{prism-uploads/fig.1_2.pdf}{%
  \includegraphics[width=0.9\columnwidth]{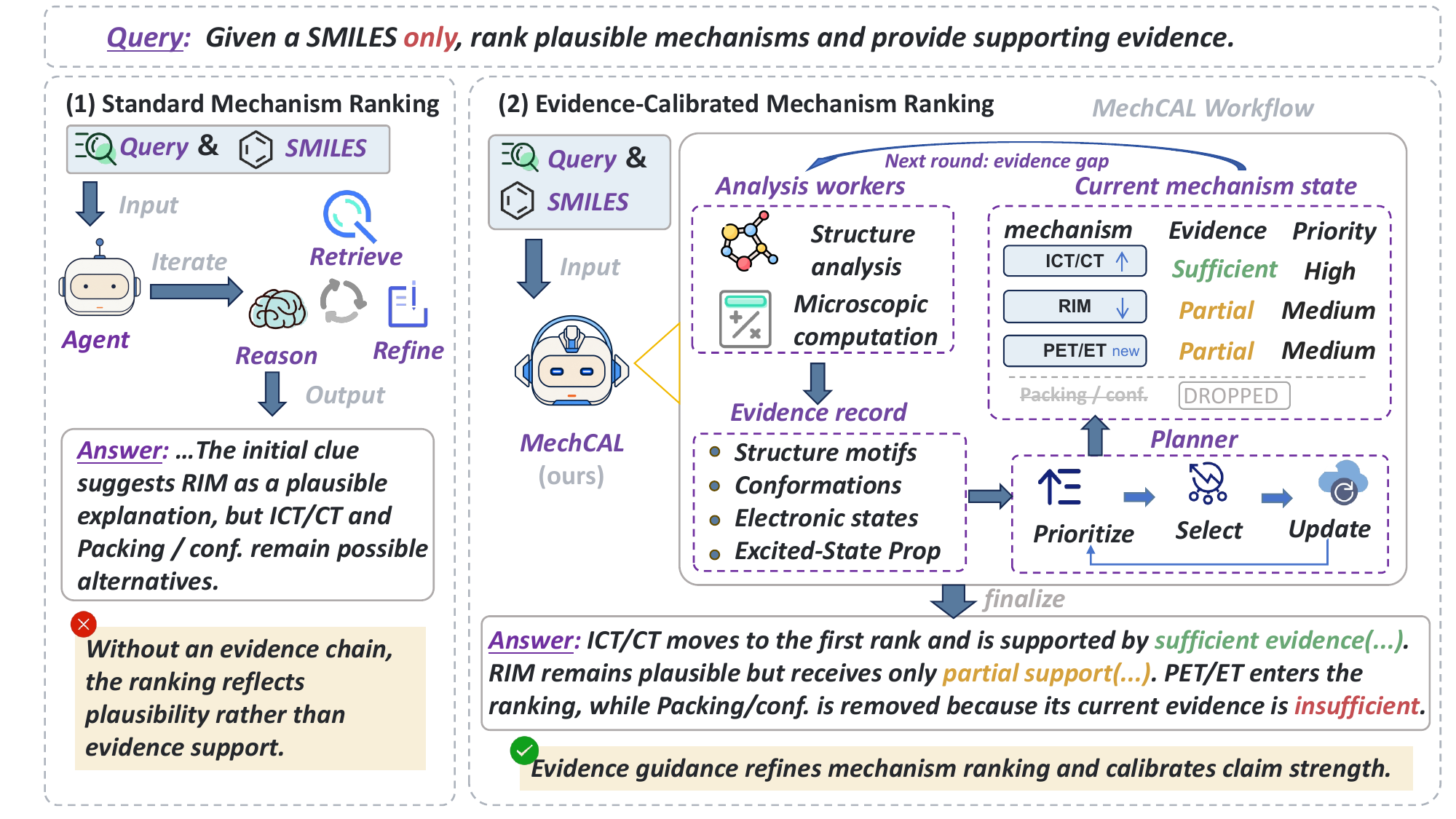}%
}{%
  \fbox{\parbox{0.85\columnwidth}{\centering Figure placeholder: \texttt{prism-uploads/fig.1\_2.pdf}}}%
}
\caption{Standard versus evidence-calibrated mechanism ranking. (1) Reasoning from a SMILES string can identify plausible mechanisms but does not show whether the evidence supports them. (2) MechCAL collects structural and computational evidence to update the ranking and reports an internal support level for each mechanism, which controls how strongly the final claim is stated.}
\label{fig:overview}
\end{figure}

In recent years, scientific agents based on large language models (LLMs) have been increasingly applied to the study of molecules and materials. These agents can call tools, retrieve information, and summarize large amounts of data~\citep{wang2023scientific,boiko2023autonomous,bran2024augmenting,lu2024ai}. These capabilities have led to promising progress in molecular property prediction. Such tasks are often evaluated by whether the predicted properties match reference results. However, explaining why a particular molecular behavior occurs requires more than a matching prediction. Multiple mechanisms may be proposed to explain the same behavior, and the strength of each explanation depends on the supporting evidence.
Such evidence allows researchers to test, compare, and refine proposed mechanisms~\citep{machamer2000thinking,bechtel2005explanation,illari2012mechanism}.

Despite this need, scientific agents for molecular and materials research are still often evaluated primarily through agreement with reference results~\citep{zhang2024honeycomb,pham2026chemgraph}. Recall metrics capture whether reported mechanisms are recovered~\citep{do2019graph,narganes2023pwas,yan2025labelmix}, but they do not show whether the submitted evidence supports those predictions. This distinction matters because a structural feature may make a mechanism plausible without providing enough evidence for a strong claim. Mechanism evaluation should therefore assess mechanism ranking and evidence support separately.

Molecular photophysics provides a representative setting because a molecule's behavior may arise from multiple mechanisms across different environments and experimental conditions~\citep{hong2011aggregation,mei2015aggregation,guan2021what,hestand2018expanded}. These mechanisms may act together or compete with one another. Distinguishing them often requires evidence beyond molecular structure. Even so, molecular structure provides a natural starting point and is commonly represented by a SMILES string in computational analysis. A SMILES string captures molecular connectivity and structural motifs, but not aggregation state, crystal packing, host environment, spectra, lifetimes, or excited-state dynamics. It can therefore suggest plausible mechanisms without uniquely determining which ones operate under a particular condition. For example, a hydroxyl group may suggest excited-state intramolecular proton transfer (ESIPT), but this feature alone does not show that ESIPT occurs under the relevant conditions~\citep{ghiggino1986effect}. PhotoMechBench therefore treats the problem as ranking plausible mechanisms and evaluating their evidence, rather than inferring one unique mechanism from SMILES.

To formulate the above problem as a reproducible evaluation challenge, we propose \textbf{PhotoMechBench}. It contains 120 cases from recent primary studies in molecular photophysics and covers 11 mechanism families. Approximately 87\% of the cases include multiple mechanisms and multiple types of evidence, which is common in real-world research. To construct reliable reference annotations, we design a pipeline that combines LLM-assisted extraction with expert review. These reference annotations record the mechanisms reported in the source papers.

At inference time, the verified SMILES is the only case-specific input; the molecular name, source paper, and experimental measurements are unavailable. Based on this input, the system ranks three distinct mechanisms and, for each, reports supporting evidence, limitations of that evidence, and additional validation needs. PhotoMechBench then evaluates two complementary aspects. Reference annotations measure whether the ranking recovers mechanisms reported in the source papers. MechRubric separately rates the submitted evidence as ``sufficient,'' ``partial,'' or ``insufficient'' using criteria tailored to each mechanism. This distinction matters because different mechanisms require different forms of evidence. Finally, ES-nDCG@3 combines reference relevance with the MechRubric rating at each rank, with greater weight placed on mechanisms near the top. A high score therefore requires both an accurate mechanism order and strong evidence support.

We evaluate direct LLM reasoning, specialized chemistry models, and general and chemistry agent systems. These baselines do not perform satisfactorily on both targets. We therefore propose \textsc{MechCAL}, which treats ranking as a competition among plausible explanations. In each round, it identifies evidence gaps, collects targeted structural or computational evidence through MCP, updates the ranking, and audits whether the evidence supports each claim. Unresolved gaps guide the next round. Experiments show improvements in both mechanism recovery and evidence-supported ranking.

Our contributions are threefold:
\begin{enumerate}
    \item We formulate a task that separates mechanism ranking from the evaluation of evidence support.
    \item We introduce \textbf{PhotoMechBench}, which contains 120 cases from recent molecular photophysics research and covers 11 mechanism families. We also provide \textbf{MechRubric} and the \textbf{ES-nDCG@3} metric to empower the benchmark.
    \item We develop \textsc{MechCAL}, an agent-loop framework that iteratively collects evidence, updates mechanism rankings, and examines the strength of each mechanism claim.
\end{enumerate}

\section{Related Work}

\noindent\textbf{Scientific Agents.}
LLM-based scientific agents combine language models with planning, retrieval, code execution, and domain-specific tools. They have been used in chemistry and materials science, biology, astronomy, and weather science~\citep{bran2024augmenting,boiko2023autonomous,zhang2024honeycomb,qu2026crisprgpt,moss2025aicosmologist,varambally2026zephyrus}. Existing systems use one of two main designs: a single agent with tools or a multi-agent system~\citep{ghafarollahi2025sciagents,swanson2025virtual,zhang2025simagents}. These designs support experiment planning, data analysis, and hypothesis generation. Most existing systems emphasize workflow completion or final output quality, whereas our task evaluates both mechanism ranking and evidence support.

\noindent\textbf{Photophysical Mechanisms.}
Photophysical mechanism ranking asks which processes may plausibly contribute to a molecule's emission. These processes include light emission, energy loss without emission, charge or proton transfer, and interactions between nearby molecules~\citep{lakowicz2006principles,penfold2018spin,aquino2005excited}. However, they are not mutually exclusive. Several processes may act together or compete within the same molecule~\citep{mei2015aggregation,guan2021what}. As a result, the same molecule may be governed by different mechanisms in different settings. Changes in solvent, molecular shape, or packing can affect the outcome~\citep{grabowski2003structural,hestand2018expanded}. Recent machine-learning studies predict observable properties such as emission wavelengths and quantum yields from molecular structure and solvent information~\citep{souza2025predicting}. However, these predictions do not identify the contributions of competing mechanisms or assess their evidence support. Distinguishing mechanisms usually requires spectra, kinetics, and structural or computational analyses~\citep{maiuri2020ultrafast,mai2020molecular}. PhotoMechBench therefore retains multiple mechanisms reported by each source study and evaluates mechanism recovery separately from evidence support.

\noindent\textbf{Evidence Evaluation.}
Recent scientific-agent benchmarks evaluate executable programs, simulated discovery, and research replication~\citep{chen2025scienceagentbench,jansen2024discoveryworld,starace2025paperbench}. Even with detailed rubrics, they mainly score actions, artifacts, or task outcomes. Scientific claim-verification benchmarks instead test whether textual or multimodal evidence supports a claim~\citep{wadden2020scifact,wang2025sciver}, but generally use provided or retrieved literature. PhotoMechBench evaluates case-specific structural and computational evidence for each predicted mechanism. MechRubric defines mechanism-specific support criteria, while ES-nDCG@3 combines the resulting evidence score with reference relevance and ranking position. Overall, our work studies targeted evidence acquisition and whether the resulting evidence supports each prediction.

\section{PhotoMechBench}
\subsection{Task Definition}

PhotoMechBench poses a SMILES-only challenge. A system must recover source-reported mechanisms and support each prediction with evidence. The benchmark contains 120 cases and uses a shared pool of 11 mechanism families. Each case includes a verified SMILES string $x_i$ and a hidden reference set $\mathcal{R}_i=\{(m,r,g)\}$ derived from its source paper. Here, $m$ identifies a mechanism family and $r$ its reported role: primary, co-primary, or secondary. The value $g$ is the gain assigned to that role. All reported mechanisms are retained instead of being reduced to one label. As a result, 104 cases contain two to four reference mechanisms.

PhotoMechBench evaluates systems along two axes. Top-1 Primary and Recall@3 measure mechanism recovery against hidden references. MechRubric independently scores the submitted evidence. These scores determine Support@Top1 and contribute to ES-nDCG@3. This separation distinguishes recovering a mechanism from supporting it.

At inference, a system receives only $x_i$. It ranks three distinct mechanism families and submits evidence for each. For each prediction, it also reports a confidence value, an internal support level, a claim status, and remaining validation needs. These self-reported fields do not enter any metric directly. Complete input, output, and scoring formats are provided in the appendix.

\subsection{Benchmark Construction}

Each PhotoMechBench case is constructed from one molecule and its corresponding source paper. Construction produces two evaluation components: a verified SMILES string and a hidden set of source-reported mechanism annotations. Annotation uses a fixed pool of 11 mechanism families from the molecular photophysics literature. The pool spans restricted motion, molecular environment, charge transfer, aggregate interactions, and excited-state pathways~\citep{leung2014restriction,crespo2019exploring,grabowski2003structural,hestand2018expanded}. The family list was fixed before candidate discovery, and the families are not mutually exclusive.

The construction pipeline first used GPT-5.5~\citep{openai2026gpt55} to assist with structured extraction and annotation drafting, but its outputs were treated only as proposals. Two human reviewers then made all final decisions. One is a PhD researcher in computer science, and the other is a PhD researcher in materials physics. They conducted the verification over \emph{two months}. The detailed construction process was carried out in three stages.

\noindent\textbf{Stage 1: Candidate discovery.}
This stage built the candidate pool across the predefined taxonomy. We conducted targeted searches for recent primary studies and collected approximately ten candidate papers per family; a paper could contribute more than one molecule. We prioritized studies with a verifiable molecular structure and detailed mechanism analysis. Each search family served only as an entry point and did not determine the final annotations. Selected papers could report additional mechanisms, and candidate sets could overlap across searches.

\noindent\textbf{Stage 2: Record construction.}
This stage produced a reviewed raw record containing the verified SMILES and the evidence chain behind each reported interpretation. An extraction tool first drafted four components from the source paper: the molecular structure, experimental observations, mechanism interpretations, and supporting evidence. The human reviewers checked each component against the paper. They also verified the molecular identity and normalized the SMILES.

\noindent\textbf{Stage 3: Case annotation.}
This stage assigned mechanism-family labels and roles to the interpretations in each reviewed record. An annotation tool first drafted guidelines for assigning \emph{primary}, \emph{co-primary}, and \emph{secondary} roles. The human reviewers checked the supporting literature and refined the family-boundary rules and role definitions. These rules and definitions were fixed before case-level annotation.

The annotation tool then proposed a mechanism-family label and role for every interpretation. The human reviewers checked every proposal against the source paper. They revised, added, or removed annotations when needed. Cases with unresolved molecular identities or ambiguous roles were excluded. The approved labels and roles, together with their fixed gains, form the hidden reference $\mathcal{R}_i$. This reference and the verified SMILES $x_i$ form the final evaluation case. The raw evidence record is retained for audit but is not available during inference.

The final label distribution reflects the available literature rather than artificial balancing. RIM/RIR/RIV and ICT/TICT/CT occur most often because they have larger bodies of literature with detailed mechanism analyses. The appendix provides the complete taxonomy and its literature basis, prompts and output formats, implementation details, full label distributions, and additional quality-control procedures.

\subsection{Mechanism Ranking and Evidence Support}

PhotoMechBench evaluates two questions. First, can a system recover and rank the mechanisms reported in the source paper? Second, does the submitted evidence support each predicted mechanism?

\noindent\textbf{Mechanism Recovery and Ranking.}
Let $\mathcal{R}_i$ denote the hidden reference for case $i$. Each entry contains a mechanism $m$ and its source-paper role $r$. The role determines its reference gain $g$. Primary and co-primary mechanisms receive a gain of 2, while secondary mechanisms receive a gain of 1. An unmatched prediction receives a gain of 0.

We report Top-1 Primary and Recall@3. Top-1 Primary equals 1 when the first prediction matches a primary or co-primary mechanism. Let $M_i^{\mathrm{ref}}=\{m\mid(m,r,g)\in\mathcal{R}_i\}$ denote the set of distinct reference mechanisms. Recall@3 is the fraction of these mechanisms recovered by the three predictions. Both metrics evaluate mechanism recovery and ranking without considering the submitted evidence.

\noindent\textbf{Evidence Support.}
We use MechRubric to assess how well the submitted evidence supports each predicted mechanism. An LLM first drafted literature-based criteria for each mechanism family. The same two human reviewers checked the cited sources and refined these criteria. The final rubric was fixed before evaluation and contains no case-level answers.

Following established LLM-as-a-Judge frameworks~\citep{zheng2023judging,liu2023geval}, we use an LLM judge to apply MechRubric to each prediction. The three predictions are evaluated independently. For each prediction, the judge receives the submitted prediction, consisting of the predicted mechanism, the submitted evidence, and the system's self-reported confidence, support strength, and claim status, together with the MechRubric criteria for that mechanism. It determines whether the evidence supports the predicted mechanism under those criteria and is instructed not to treat cautious wording or proposed validation as evidence. To separate evidence assessment from mechanism recovery, the judge cannot access the source paper, hidden reference, or method identity. The judge model and inference configuration are specified in the experimental setup.

For prediction $j$, the judge assigns $e_j \in \{0,0.5,1\}$. A score of $0$ indicates insufficient support. A score of $0.5$ indicates partial or proxy support, while $1$ indicates sufficient support under MechRubric. These levels are not probabilities and do not imply experimental confirmation. Support@Top1 is the fraction of cases with $e_1 \geq 0.5$.

Support@Top1 evaluates evidence without considering agreement with the hidden reference. A supported but unmatched mechanism can therefore receive credit. We introduce ES-nDCG@3 to connect mechanism relevance, ranking, and evidence support. It extends nDCG~\citep{jarvelin2002cumulated} by weighting each reference gain with its evidence score:
\begin{equation}
\mathrm{ES\mbox{-}nDCG}@3 =
\frac{1}{\mathrm{IDCG}@3}
\sum_{j=1}^{3}
\frac{g(\hat{m}_j)e_j}{\log_2(j+1)},
\label{eq:es_ndcg}
\end{equation}
where $g(\hat{m}_j)$ is the hidden-reference gain of prediction $\hat{m}_j$, and $e_j$ is its evidence score. $\mathrm{IDCG}@3$ is the maximum discounted gain under an ideal reference ranking. An unmatched mechanism has $g(\hat{m}_j)=0$. A high score therefore requires source-reported mechanisms near the top and evidence that supports them. All metrics are computed per case and then averaged over the benchmark.

\section{Method}
\label{sec:method}

\begin{figure*}[!t]
\centering
\IfFileExists{prism-uploads/fig.2.pdf}{%
  \includegraphics[width=\textwidth]{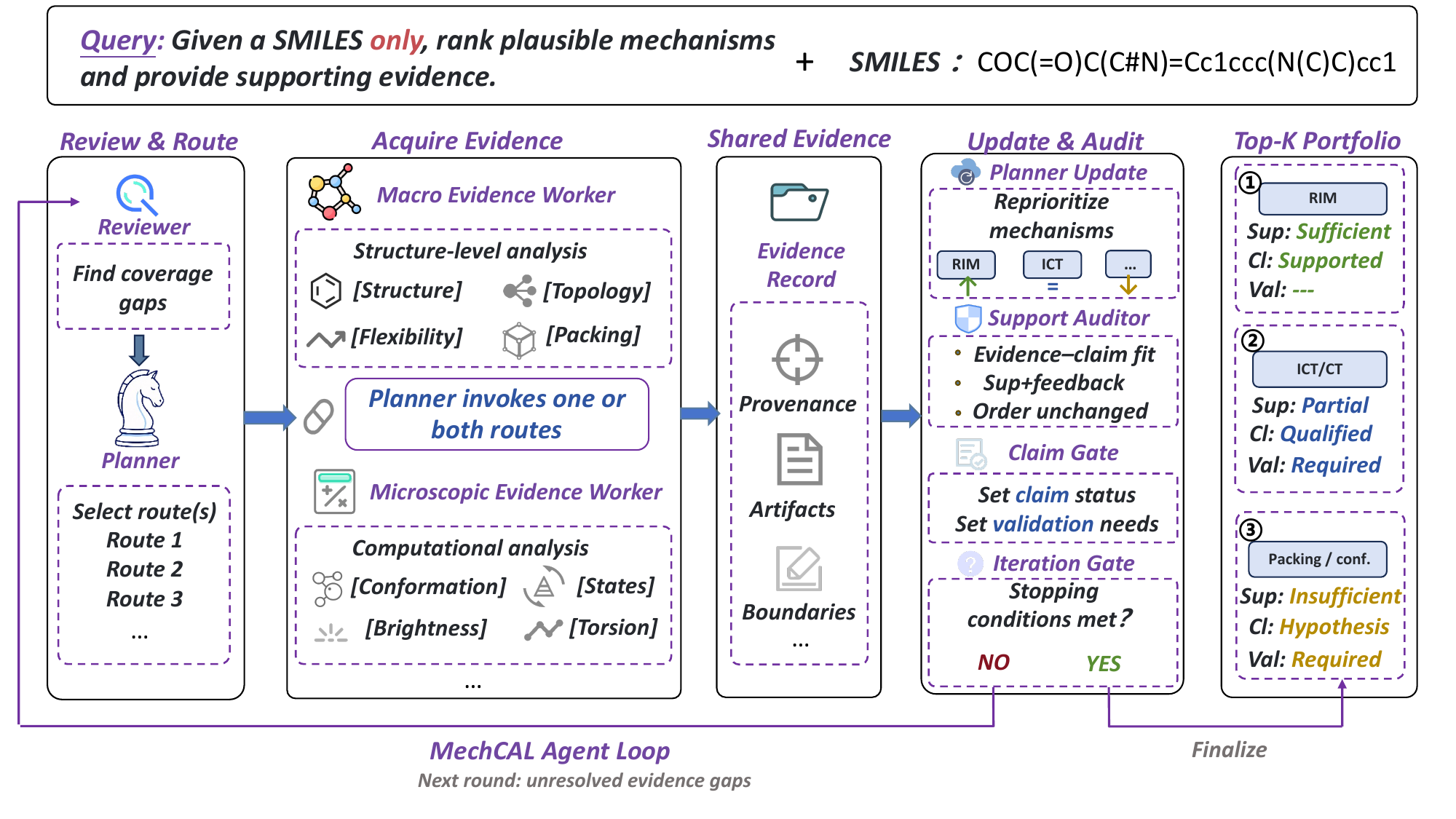}%
}{%
  \fbox{\parbox{0.9\textwidth}{\centering Figure placeholder: \texttt{prism-uploads/fig.2.pdf}}}%
}
\caption{Overview of \textsc{MechCAL}. Each round reviews coverage, collects evidence through one or both routes, updates the ranking, audits its support, and applies the stopping rule. The latest audited portfolio forms the Top-$K$ output.}
\label{fig:mechcal_workflow}
\end{figure*}

\textsc{MechCAL} collects structural and computational evidence before constructing a mechanism ranking, then iteratively updates the ranking and audits its claims. Figure~\ref{fig:mechcal_workflow} summarizes the workflow, and Algorithm~\ref{alg:mechcal_inference} gives the inference procedure.

\begin{algorithm}[t]
\refstepcounter{algorithm}
\addcontentsline{loa}{algorithm}{\protect\numberline{\thealgorithm}\textsc{MechCAL} inference}
\label{alg:mechcal_inference}
\begin{tcolorbox}[
  enhanced,
  colback=blue!4,
  colframe=blue!85!black,
  colbacktitle=blue!85!black,
  coltitle=white,
  fonttitle=\bfseries\large,
  title={Algorithm~\thealgorithm: \textsc{MechCAL} inference},
  arc=2mm,
  outer arc=2mm,
  boxrule=0.9pt,
  left=2mm,
  right=2mm,
  top=1.5mm,
  bottom=1.5mm
]
\footnotesize
\begin{algorithmic}[1]
\REQUIRE{} SMILES $x$, mechanism pool $\mathcal{M}$, $K=3$, $R_{\min}=5$, and $R_{\max}=30$
\item[\textbf{Notation:}] $E$: Evidence Record; $P$: mechanism portfolio; $A$: audit output; $H$: portfolio history; $c$: coverage memo; $Q$: selected evidence routes; $C$: claim states; $r$: round index
\ENSURE{} Top-$K$ Portfolio
\STATE{} $E \gets \emptyset$, $P \gets \textsc{Unknown}$
\STATE{} $A \gets \emptyset$, $H \gets \emptyset$
\STATE{} $c \gets \textsc{Reviewer}(x,\mathcal{M},E,P)$
\STATE{} $Q \gets \textsc{Planner.SelectRoutes}(c)$
\STATE{} $E \gets E \cup \textsc{CollectEvidence}(Q,x)$
\STATE{} \COMMENT{The first round collects evidence only}
\FOR{$r=2,\ldots,R_{\max}$}
\STATE{} $P \gets \textsc{Planner.Update}(x,\mathcal{M},E,c,A)$
\STATE{} \COMMENT{The first call uses the reducer}
\STATE{} $A \gets \textsc{SupportAuditor}(x,E,P)$
\STATE{} $C \gets \textsc{ClaimGate}(P,A)$
\STATE{} $H \gets H \cup \{(P,C)\}$
\IF{$r \geq R_{\min}$ \textbf{and}
$\textsc{IterationGate}(H,E,A,r,R_{\max})=\textsc{Stop}$}
\STATE{} \textbf{break}
\ENDIF{}
\STATE{} $c \gets \textsc{Reviewer}(x,\mathcal{M},E,P)$
\STATE{} $Q \gets \textsc{Planner.SelectRoutes}(c)$
\STATE{} $E \gets E \cup \textsc{CollectEvidence}(Q,x)$
\ENDFOR{}
\RETURN{} $\textsc{FinalizeTopK}(P,A,C,E,K)$
\end{algorithmic}
\end{tcolorbox}
\end{algorithm}

\subsection{Review, Routing, and Evidence Collection}\label{sec:method_acquisition}

\textsc{MechCAL} assigns different roles and decision rights to its agents. The Planner is the only agent authorized to synthesize the recorded evidence into mechanism priorities and determine their order. The Reviewer, evidence workers, and Support Auditor provide bounded inputs or feedback. None of them can create or change the ranking.

The Reviewer looks for gaps in mechanism and evidence coverage and summarizes them in a coverage memo. In the first round, it considers only the verified SMILES and the full pool of 11 mechanisms. In later rounds, it also examines the shared Evidence Record and the current portfolio. The Planner uses the resulting memo to select the Macro route, the Microscopic route, or both. The first round collects evidence without producing a mechanism ranking.

The Macro Evidence Worker uses RDKit~\citep{landrum2015rdkit} to analyze molecular structure, donor--acceptor topology, flexibility, and packing-related structural proxies. The Microscopic Evidence Worker uses Amesp~\citep{zhang2024amesp} to study conformations, electronic states, radiative brightness, and torsional responses. Both access these tools through MCP~\citep{mcp2025specification} and write their findings to the shared Evidence Record. Each item links a checkable finding to its provenance, generated artifacts, and applicability boundaries, with supporting and conflicting findings stored separately. Only recorded findings enter Planner updates.

\subsection{Mechanism Ranking and Claim Audit}
\label{sec:mechanism_ranking_audit}

The first Planner update initializes priorities with a deterministic reducer that maps each recorded evidence item to the mechanisms it can inform. Later updates rebuild the ranking from the verified SMILES, Evidence Record, coverage memo, and audit feedback. Previous ordinal positions are withheld so that the Planner reconstructs the ranking rather than adjusting the earlier order.
The Support Auditor verifies cited findings against the Evidence Record and checks for proxy overreach, missing boundaries, conflicts, and unsupported claims. It assigns Sufficient, Partial, or Insufficient support and returns feedback, but cannot add evidence or change the mechanism order.
A deterministic Claim Gate maps Sufficient to Supported, Partial to Qualified with further validation, and Insufficient to Hypothesis or Underdetermined. These claim states do not affect the ranking. This internal audit is independent of MechRubric, which is used only by the external judge after inference.

Rather than ending after a single audit, the loop runs for at least five and at most thirty rounds. R001 counts toward the five-round minimum even though it collects evidence without producing a mechanism ranking. Starting at R005, the deterministic Iteration Gate evaluates early stopping using the latest two valid Planner rankings. The ranking is considered stable only when these two rankings contain the same three mechanisms in the same order with the same claim statuses; any label change, rank exchange, or claim-status change resets this condition. If it is not satisfied, the loop continues until it is met or the 30-round budget is reached. The complete stopping conditions are provided in the appendix.

When the Iteration Gate stops the loop, the system returns the Top-$K$ Portfolio. If the round budget is exhausted, unresolved claims remain qualified or underdetermined rather than being treated as resolved. The final portfolio contains three distinct ranked mechanisms together with their evidence, internal support levels, claim statuses, and remaining validation needs.

\section{Experiments}\label{sec:experiments}
We evaluate \textsc{MechCAL} across backbones and baselines, then study its components and inference behavior.

\subsection{Experimental Setup}\label{sec:experimental_setup}

We evaluate all methods on the 120 PhotoMechBench cases under the same closed-book setting. Each method receives only the verified SMILES and the shared pool of 11 mechanism families. All methods follow the shared input and output schema defined above. Implementation details, per-case resource statistics (round counts, tool actions, token usage, and runtime), and paired bootstrap confidence intervals are reported in the appendix. Top-1 Primary and Recall@3 measure mechanism recovery, Support@Top1 measures evidence support for the first prediction, and ES-nDCG@3 measures evidence-supported mechanism ranking. All metrics are computed per case and then averaged over the benchmark.

We compare Direct LLM, Tool-augmented LLM, and \textsc{MechCAL} using DeepSeek-V4-Flash, DeepSeek-V4-Pro, and GPT-5.5 High as backbones~\citep{deepseekai2026deepseekv4,openai2026gpt55}.
Direct LLM produces a single response without tools, whereas Tool-augmented LLM uses a ReAct-style loop~\citep{yao2023react} with the same RDKit and Amesp tools but without \textsc{MechCAL}'s explicit portfolio, iterative coverage review, or support audit. CommonPrior@3 returns the same three fixed mechanism families for every case. We also evaluate Chem-R-8B~\citep{wang2025chemr} and the Intern-S1 series~\citep{bai2025interns1,zou2026interns1pro} under direct inference to test whether domain specialization alone is sufficient. For agentic baselines, we include Codex~\citep{openai2026codexloop} under GPT-5.5 High and adapted ChemGraph~\citep{pham2026chemgraph} under both DeepSeek-V4-Flash and GPT-5.5 High. Adapted ChemGraph retains its Planner\textendash{}Executor graph workflow but uses the same RDKit and Amesp tools as \textsc{MechCAL}. Tool-augmented LLM and adapted ChemGraph are limited to 30 tool actions per case, whereas \textsc{MechCAL} is bounded by its 30-round budget and may terminate earlier under the stopping rule described above. Per-case resource usage is reported in the appendix.

We use DeepSeek-V4-Flash as the fixed judge for all systems. Because LLM judges may exhibit systematic biases~\citep{zheng2023judging}, we restrict the information provided to the judge. For each prediction, the judge receives the predicted mechanism, the submitted evidence, the system's self-reported confidence, support strength, and claim status, and the relevant MechRubric criteria. It cannot see the source paper, hidden reference, or method identity. Because the self-reported fields remain visible, the judge prompt explicitly states that cautious boundary statements and proposed validation do not count as evidence. To assess the reliability of this evaluation, human reviewers independently re-scored all three predictions for 30 of the 120 cases (90 judgments) using the same MechRubric criteria; human and judge scores agreed on 85\% of these judgments (see appendix).

Except for Chem-R-8B, all model inferences use official APIs provided by their respective developers. Chem-R-8B is evaluated using its released checkpoint. Following the recommended configuration for the Intern-S1 series, we set the temperature to $0.7$ and top-$p$ to $1.0$. For all other models, both the temperature and top-$p$ are set to $1.0$. Exact model identifiers, prompts, retry rules, and execution settings are provided in the appendix.

\subsection{Main Results}\label{sec:main_results}
\begin{table*}[!htbp]
\centering
\footnotesize
\setlength{\tabcolsep}{4.2pt}
\begin{tabular}{@{}llcccc@{}}
\toprule
Backbone / Prior
& Inference Framework
& Top-1 Primary $\uparrow$
& Recall@3 $\uparrow$
& ES-nDCG@3 $\uparrow$
& Support@Top1 $\uparrow$ \\
\midrule
Rule prior
& CommonPrior@3
& 0.333 & 0.466 & 0.000 & 0.000 \\
\midrule

DeepSeek-V4-Flash
& Direct LLM
& 0.383 & 0.448 & 0.162 & 0.800 \\
& Tool-augmented LLM
& 0.333 & 0.414 & 0.165 & 0.625 \\
& \textsc{MechCAL}
& \textbf{0.425} & \textbf{0.647} & \textbf{0.288} & \textbf{0.867} \\
\midrule

DeepSeek-V4-Pro
& Direct LLM
& 0.417 & 0.451 & 0.185 & \textbf{0.858} \\
& Tool-augmented LLM
& 0.350 & 0.441 & 0.195 & 0.792 \\
& \textsc{MechCAL}
& \textbf{0.425} & \textbf{0.647} & \textbf{0.279} & 0.808 \\
\midrule

GPT-5.5 High
& Direct LLM
& 0.433 & 0.517 & 0.223 & 0.858 \\
& Tool-augmented LLM
& 0.425 & 0.508 & 0.222 & 0.825 \\
& \textsc{MechCAL}
& \textbf{0.458} & \textbf{0.678} & \textbf{0.313} & \textbf{0.975} \\
\bottomrule
\end{tabular}
\caption{Core framework comparison across general-purpose backbones. CommonPrior@3 is included as a backbone-free reference. Bold denotes the best result within each backbone.}\label{tab:main_results}
\end{table*}

\begin{table*}[!htbp]
\centering
\footnotesize
\setlength{\tabcolsep}{4.2pt}
\begin{tabular}{@{}llcccc@{}}
\toprule
Backbone / Model
& Inference System
& Top-1 Primary $\uparrow$
& Recall@3 $\uparrow$
& ES-nDCG@3 $\uparrow$
& Support@Top1 $\uparrow$ \\
\midrule

\multicolumn{6}{l}{\textit{(a) Specialized models under direct inference}} \\
\addlinespace[2pt]
Chem-R-8B
& Direct inference
& 0.333 & 0.298 & 0.001 & 0.000 \\
Intern-S1-mini
& Direct inference
& 0.225 & 0.365 & 0.054 & 0.283 \\
Intern-S1
& Direct inference
& \textbf{0.400} & \textbf{0.434} & 0.118 & 0.525 \\
Intern-S1-Pro
& Direct inference
& 0.367 & 0.396 & \textbf{0.157} & \textbf{0.742} \\

\midrule
\multicolumn{6}{l}{\textit{(b) External agent systems}} \\
\addlinespace[2pt]
DeepSeek-V4-Flash
& Adapted ChemGraph
& 0.383 & 0.434 & 0.222 & 0.808 \\
& \textsc{MechCAL}
& \textbf{0.425} & \textbf{0.647} & \textbf{0.288} & \textbf{0.867} \\
\addlinespace[2pt]

GPT-5.5 High
& Adapted ChemGraph
& 0.375 & 0.490 & 0.246 & \textbf{0.975} \\
& Codex
& \textbf{0.508} & \textbf{0.689} & 0.293 & 0.867 \\
& \textsc{MechCAL}
& 0.458 & 0.678 & \textbf{0.313} & \textbf{0.975} \\
\bottomrule
\end{tabular}
\caption{Comparison with specialized models and external agent systems. Panel (a) evaluates specialized models under direct inference. Panel (b) compares external agent systems; the \textsc{MechCAL} rows reproduce the corresponding results from Table~\ref{tab:main_results}. Bold denotes the best specialized model in Panel (a) or the best result within each backbone group in Panel (b), including ties.}
\label{tab:specialized_agent_results}
\end{table*}

Table~\ref{tab:main_results} compares the three core frameworks across general-purpose backbones. Tool-augmented LLM does not consistently improve over direct inference and sometimes lowers mechanism recovery. In contrast, \textsc{MechCAL} improves Recall@3 by $31.1\%$--$44.4\%$ and ES-nDCG@3 by $40.4\%$--$77.8\%$ relative to Direct LLM. These gains remain consistent across all three backbones. Support@Top1 varies by model, but \textsc{MechCAL} achieves the highest ES-nDCG@3 in every backbone group. Thus, tool access alone does not account for the improvement. The rule-based CommonPrior@3 reaches a Recall@3 of $0.466$, above Direct LLM with both DeepSeek backbones, which indicates that recovery metrics alone can reward frequency priors over the label distribution. Because it submits no evidence, its ES-nDCG@3 and Support@Top1 are zero, which illustrates why PhotoMechBench scores evidence support separately.

Panel~(a) of Table~\ref{tab:specialized_agent_results} shows that domain specialization is also insufficient by itself. Chem-R-8B provides almost no evidence-support credit, while the Intern-S1 variants remain below the general-purpose Direct LLMs on Recall@3 and the two evidence metrics, although Intern-S1 slightly exceeds DeepSeek-V4-Flash on Top-1 Primary. Their evidence-support scores increase across the series, but mechanism recovery does not improve monotonically. Domain-specific training therefore does not replace case-specific evidence collection.

Panel (b) of Table~\ref{tab:specialized_agent_results} compares \textsc{MechCAL} with external agent systems. Under DeepSeek-V4-Flash, \textsc{MechCAL} outperforms adapted ChemGraph across all four metrics. Under GPT-5.5 High, \textsc{MechCAL} improves Top-1 Primary, Recall@3, and ES-nDCG@3 over adapted ChemGraph while matching its Support@Top1. Codex achieves higher Top-1 Primary and Recall@3, whereas \textsc{MechCAL} obtains higher ES-nDCG@3 and Support@Top1. Overall, neither specialized training nor a general tool-using agent fully accounts for the gains of the proposed workflow.

\subsection{Ablation Study}\label{sec:ablation}

Table~\ref{tab:workflow_ablation} isolates the main parts of the \textsc{MechCAL} workflow. Running both evidence workers once improves coverage, but the Parallel-Worker Summary reaches only $0.128$ ES-nDCG@3. A Planner without iterative feedback is also insufficient. Removing feedback reduces ES-nDCG@3 from $0.288$ to $0.042$ and Support@Top1 from $0.867$ to $0.317$. These drops identify iterative revisitation as a major contributor to the full workflow.

The two routes are complementary. The Microscopic-only variant achieves higher Recall@3 (0.472), whereas the Macro-only variant obtains higher ES-nDCG@3 and Support@Top1. Combining both routes with iterative planning performs best across all four metrics, outperforming either route and one-pass aggregation.

\begin{table*}[!htbp]
\centering
\footnotesize
\setlength{\tabcolsep}{2.3pt}
\begin{tabular}{@{}lcccccccc@{}}
\toprule
& \multicolumn{4}{c}{Workflow Configuration}
& \multicolumn{4}{c}{Performance} \\
\cmidrule(lr){2-5}
\cmidrule(lr){6-9}
Method
& Macro
& Micro
& Planner
& Iteration
& T1-P $\uparrow$
& R@3 $\uparrow$
& ES-N@3 $\uparrow$
& S@1 $\uparrow$ \\
\midrule

Parallel-Worker Summary
& $\checkmark$ & $\checkmark$ & \textendash{} & \textendash{}
& 0.275 & 0.481 & 0.128 & 0.600 \\

\textsc{MechCAL} \textcolor{red}{w/o} Iterative Feedback
& $\checkmark$ & $\checkmark$ & $\checkmark$ & \textendash{}
& 0.333 & 0.416 & 0.042 & 0.317 \\

\textsc{MechCAL} \textcolor{red}{w/o} Macro
& \textendash{} & $\checkmark$ & $\checkmark$ & $\checkmark$
& 0.208 & 0.472 & 0.127 & 0.675 \\

\textsc{MechCAL} \textcolor{red}{w/o} Microscopic
& $\checkmark$ & \textendash{} & $\checkmark$ & $\checkmark$
& 0.317 & 0.432 & 0.181 & 0.825 \\

\midrule
\textbf{Full \textsc{MechCAL}}
& $\checkmark$ & $\checkmark$ & $\checkmark$ & $\checkmark$
& \textbf{0.425}
& \textbf{0.647}
& \textbf{0.288}
& \textbf{0.867} \\
\bottomrule
\end{tabular}
\caption{Workflow ablation using DeepSeek-V4-Flash. Checkmarks denote available components or evidence routes. Iteration refers to repeated evidence collection and ranking updates rather than the final audit. Metrics follow Table~\ref{tab:main_results}.}\label{tab:workflow_ablation}
\end{table*}

\subsection{Workflow Analysis}

\begin{figure}[!htbp]
\centering
\IfFileExists{prism-uploads/fig.3_2.pdf}{%
  \includegraphics[width=0.85\columnwidth]{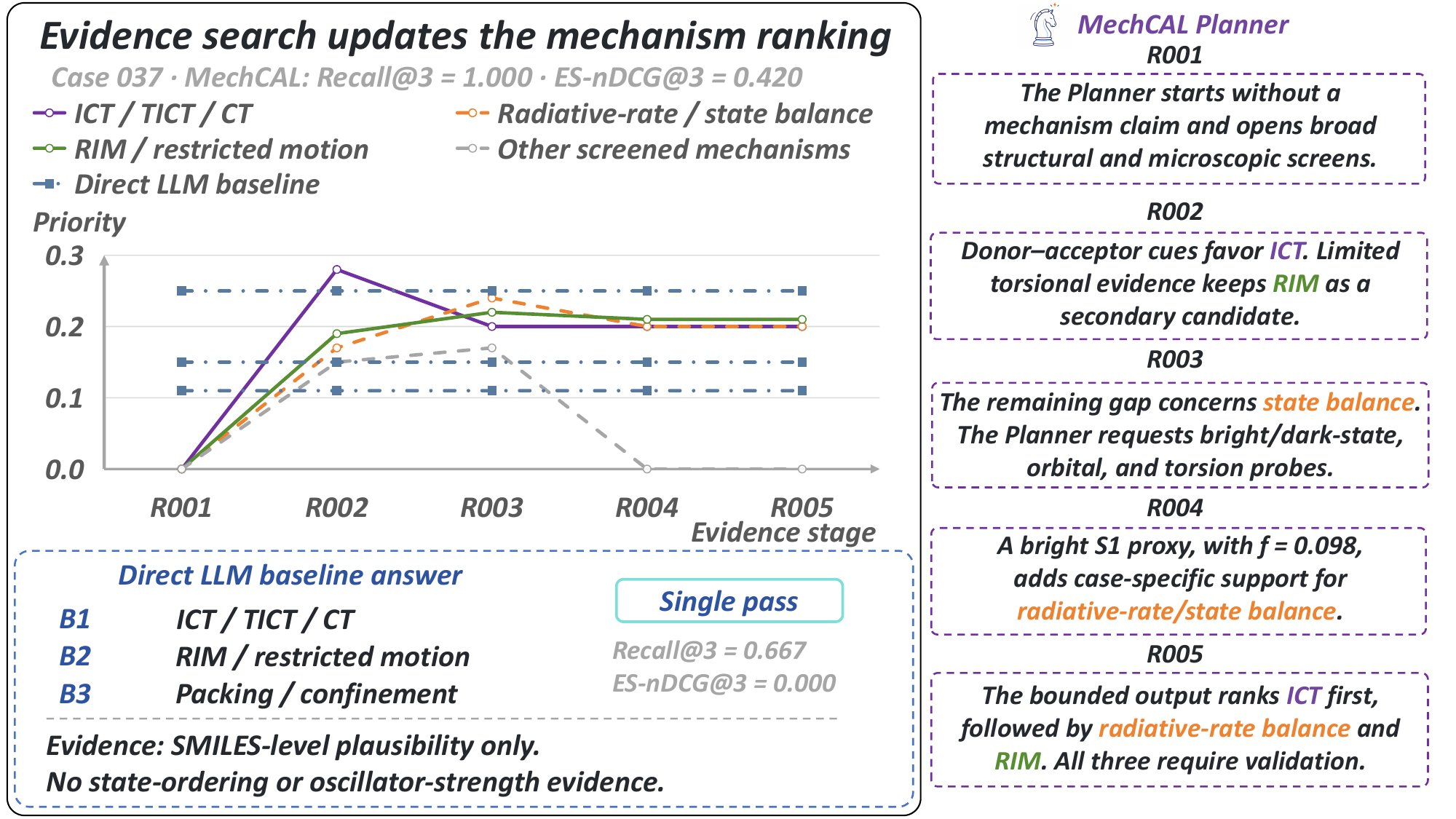}%
}{%
  \fbox{\parbox{0.8\columnwidth}{\centering Figure placeholder: \texttt{prism-uploads/fig.3\_2.pdf}}}%
}
\caption{Illustrative priority trajectory for Case 037. R001 collects evidence without ranking mechanisms. Structural evidence places ICT/TICT/CT first in R002. Targeted microscopic evidence then strengthens radiative-rate balance, and the final bounded output recovers ICT/TICT/CT, radiative-rate balance, and RIM. Vertical positions show internal priority scores; benchmark metrics are computed only from the final output.}
\label{fig:case_trajectory}
\end{figure}

Figure~\ref{fig:case_trajectory} shows how targeted evidence collection changes the mechanism ranking in Case 037. The caption summarizes the round-by-round updates.

Compared with direct inference, Recall@3 rises from 0.667 to 1.000 and ES-nDCG@3 from 0.000 to 0.420. The trajectory also separates ranking from claim strength: all three mechanisms enter the Top-3, but the available evidence keeps each claim subject to validation.

\FloatBarrier
\section{Conclusion}

We introduced PhotoMechBench and \textsc{MechCAL} to separate photophysical mechanism ranking from evidence support. Across three backbones, \textsc{MechCAL} consistently improves mechanism recovery and ES-nDCG@3 over direct LLM inference. Codex achieves higher recovery, whereas \textsc{MechCAL} obtains stronger evidence-supported ranking. Ablations confirm the value of iterative feedback and complementary evidence routes. PhotoMechBench evaluates source-reported interpretations under a SMILES-only protocol, not mechanistic proof. Evidence support is scored by a single LLM judge, DeepSeek-V4-Flash, which is also one of the evaluated backbones and the backbone of all ablations; although human re-scoring agreed with the judge on 85\% of sampled judgments, self-preference bias cannot be ruled out. Future work will add condition-specific inputs, expand the mechanism space and human validation, and verify computational claims directly against tool artifacts.

\bibliographystyle{unsrtnat}
\bibliography{references}

@article{wang2023scientific,
  title={Scientific discovery in the age of artificial intelligence},
  author={Wang, Hanchen and Fu, Tianfan and Du, Yuanqi and Gao, Wenhao and Huang, Kexin and Liu, Ziming and Chandak, Payal and Liu, Shengchao and Van Katwyk, Peter and Deac, Andreea and others},
  journal={Nature},
  volume={620},
  number={7972},
  pages={47--60},
  year={2023},
  doi={10.1038/s41586-023-06221-2},
  publisher={Nature Publishing Group UK London}
}

@article{boiko2023autonomous,
  title={Autonomous Chemical Research with Large Language Models},
  author={Boiko, Daniil A. and MacKnight, Robert and Kline, Ben and Gomes, Gabe},
  journal={Nature},
  volume={624},
  number={7992},
  pages={570--578},
  year={2023},
  doi={10.1038/s41586-023-06792-0}
}

@article{bran2024augmenting,
  title={Augmenting Large Language Models with Chemistry Tools},
  author={Bran, Andres M. and Cox, Sam and Schilter, Oliver and Baldassari, Carlo and White, Andrew D. and Schwaller, Philippe},
  journal={Nature Machine Intelligence},
  volume={6},
  number={5},
  pages={525--535},
  year={2024},
  doi={10.1038/s42256-024-00832-8}
}

@misc{lu2024ai,
  title={The AI Scientist: Towards Fully Automated Open-Ended Scientific Discovery},
  author={Lu, Chris and Lu, Cong and Lange, Robert Tjarko and Foerster, Jakob and Clune, Jeff and Ha, David},
  year={2024},
  eprint={2408.06292},
  archivePrefix={arXiv},
  primaryClass={cs.AI},
  doi={10.48550/arXiv.2408.06292}
}

@article{bechtel2005explanation,
  title={Explanation: A mechanist alternative},
  author={Bechtel, William and Abrahamsen, Adele},
  journal={Studies in History and Philosophy of Science Part C: Studies in History and Philosophy of Biological and Biomedical Sciences},
  volume={36},
  number={2},
  pages={421--441},
  year={2005},
  doi={10.1016/j.shpsc.2005.03.010},
  publisher={Elsevier}
}

@article{illari2012mechanism,
  title={What is a mechanism? Thinking about mechanisms across the sciences},
  author={Illari, Phyllis McKay and Williamson, Jon},
  journal={European journal for philosophy of science},
  volume={2},
  number={1},
  pages={119--135},
  year={2012},
  doi={10.1007/s13194-011-0038-2},
  publisher={Springer}
}

@article{machamer2000thinking,
  title={Thinking About Mechanisms},
  author={Machamer, Peter and Darden, Lindley and Craver, Carl F.},
  journal={Philosophy of Science},
  volume={67},
  number={1},
  pages={1--25},
  year={2000},
  doi={10.1086/392759}
}

@article{hong2011aggregation,
  title={{Aggregation-Induced Emission}},
  author={Hong, Yuning and Lam, Jacky W. Y. and Tang, Ben Zhong},
  journal={Chemical Society Reviews},
  volume={40},
  number={11},
  pages={5361--5388},
  year={2011},
  doi={10.1039/C1CS15113D}
}

@book{lakowicz2006principles,
  author    = {Lakowicz, Joseph R.},
  title     = {Principles of Fluorescence Spectroscopy},
  edition   = {3rd},
  publisher = {Springer},
  address   = {New York, NY},
  year      = {2006},
  doi       = {10.1007/978-0-387-46312-4}
}

@article{penfold2018spin,
  author  = {Penfold, Thomas J. and Gindensperger, Etienne and Daniel, Chantal and Marian, Christel M.},
  title   = {Spin-Vibronic Mechanism for Intersystem Crossing},
  journal = {Chemical Reviews},
  year    = {2018},
  volume  = {118},
  number  = {15},
  pages   = {6975--7025},
  doi     = {10.1021/acs.chemrev.7b00617}
}

@article{aquino2005excited,
  author  = {Aquino, Ad{\'e}lia J. A. and Lischka, Hans and H{\"a}ttig, Christof},
  title   = {Excited-State Intramolecular Proton Transfer: A Survey of {TDDFT} and {RI-CC2} Excited-State Potential Energy Surfaces},
  journal = {The Journal of Physical Chemistry A},
  year    = {2005},
  volume  = {109},
  number  = {14},
  pages   = {3201--3208},
  doi     = {10.1021/jp050288k}
}

@article{grabowski2003structural,
  author  = {Grabowski, Zbigniew R. and Rotkiewicz, Krystyna and Rettig, Wolfgang},
  title   = {Structural Changes Accompanying Intramolecular Electron Transfer: Focus on Twisted Intramolecular Charge-Transfer States and Structures},
  journal = {Chemical Reviews},
  year    = {2003},
  volume  = {103},
  number  = {10},
  pages   = {3899--4032},
  doi     = {10.1021/cr940745l}
}

@article{hestand2018expanded,
  author  = {Hestand, Nicholas J. and Spano, Frank C.},
  title   = {Expanded Theory of {H}- and {J}-Molecular Aggregates: The Effects of Vibronic Coupling and Intermolecular Charge Transfer},
  journal = {Chemical Reviews},
  year    = {2018},
  volume  = {118},
  number  = {15},
  pages   = {7069--7163},
  doi     = {10.1021/acs.chemrev.7b00581}
}

@inproceedings{chen2025scienceagentbench,
  author    = {Chen, Ziru and Chen, Shijie and Ning, Yuting and Zhang, Qianheng and Wang, Boshi and Yu, Botao and Li, Yifei and Liao, Zeyi and Wei, Chen and Lu, Zitong and Dey, Vishal and Xue, Mingyi and Baker, Frazier N. and Burns, Benjamin and Adu-Ampratwum, Daniel and Huang, Xuhui and Ning, Xia and Gao, Song and Su, Yu and Sun, Huan},
  title     = {{ScienceAgentBench}: Toward Rigorous Assessment of Language Agents for Data-Driven Scientific Discovery},
  booktitle = {The Thirteenth International Conference on Learning Representations},
  year      = {2025},
  url       = {https://proceedings.iclr.cc/paper_files/paper/2025/hash/f12b4df26344f3be803c06b555252efe-Abstract-Conference.html}
}

@inproceedings{wadden2020scifact,
  author    = {Wadden, David and Lin, Shanchuan and Lo, Kyle and Wang, Lucy Lu and van Zuylen, Madeleine and Cohan, Arman and Hajishirzi, Hannaneh},
  title     = {Fact or Fiction: Verifying Scientific Claims},
  booktitle = {Proceedings of the 2020 Conference on Empirical Methods in Natural Language Processing (EMNLP)},
  month     = nov,
  year      = {2020},
  address   = {Online},
  publisher = {Association for Computational Linguistics},
  pages     = {7534--7550},
  doi       = {10.18653/v1/2020.emnlp-main.609},
  url       = {https://aclanthology.org/2020.emnlp-main.609/}
}

@article{maiuri2020ultrafast,
  author  = {Maiuri, Margherita and Garavelli, Marco and Cerullo, Giulio},
  title   = {Ultrafast Spectroscopy: State of the Art and Open Challenges},
  journal = {Journal of the American Chemical Society},
  year    = {2020},
  volume  = {142},
  number  = {1},
  pages   = {3--15},
  doi     = {10.1021/jacs.9b10533}
}

@article{mai2020molecular,
  author  = {Mai, Sebastian and Gonz{\'a}lez, Leticia},
  title   = {Molecular Photochemistry: Recent Developments in Theory},
  journal = {Angewandte Chemie International Edition},
  year    = {2020},
  volume  = {59},
  number  = {39},
  pages   = {16832--16846},
  doi     = {10.1002/anie.201916381}
}

@article{mei2015aggregation,
  author  = {Mei, Ju and Leung, Nelson L. C. and Kwok, Ryan T. K. and Lam, Jacky W. Y. and Tang, Ben Zhong},
  title   = {Aggregation-Induced Emission: Together We Shine, United We Soar!},
  journal = {Chemical Reviews},
  year    = {2015},
  volume  = {115},
  number  = {21},
  pages   = {11718--11940},
  doi     = {10.1021/acs.chemrev.5b00263}
}

@article{guan2021what,
  author  = {Guan, Jianxin and Shen, Chengzhen and Peng, Jie and Zheng, Junrong},
  title   = {What Leads to Aggregation-Induced Emission?},
  journal = {The Journal of Physical Chemistry Letters},
  year    = {2021},
  volume  = {12},
  number  = {17},
  pages   = {4218--4226},
  doi     = {10.1021/acs.jpclett.0c03861}
}

@article{ghiggino1986effect,
  author  = {Ghiggino, K. P. and Scully, A. D. and Leaver, I. H.},
  title   = {Effect of Solvent on Excited-State Intramolecular Proton Transfer in Benzotriazole Photostabilizers},
  journal = {The Journal of Physical Chemistry},
  year    = {1986},
  volume  = {90},
  number  = {21},
  pages   = {5089--5093},
  doi     = {10.1021/j100412a042}
}

@article{ghafarollahi2025sciagents,
  author  = {Ghafarollahi, Alireza and Buehler, Markus J.},
  title   = {{SciAgents}: Automating Scientific Discovery Through Bioinspired Multi-Agent Intelligent Graph Reasoning},
  journal = {Advanced Materials},
  volume  = {37},
  number  = {22},
  pages   = {2413523},
  year    = {2025},
  doi     = {10.1002/adma.202413523},
  url     = {https://doi.org/10.1002/adma.202413523}
}

@article{swanson2025virtual,
  author  = {Swanson, Kyle and Wu, Wesley and Bulaong, Nash L. and Pak, John E. and Zou, James},
  title   = {The Virtual Lab of {AI} Agents Designs New {SARS-CoV-2} Nanobodies},
  journal = {Nature},
  volume  = {646},
  pages   = {716--723},
  year    = {2025},
  doi     = {10.1038/s41586-025-09442-9},
  url     = {https://doi.org/10.1038/s41586-025-09442-9}
}

@inproceedings{zhang2025simagents,
  author    = {Zhang, Xiaowen and Bi, Zhenyu and LaChance, Patrick and Wang, Xuan and Di Matteo, Tiziana and Croft, Rupert},
  title     = {{SimAgents}: Bridging Literature and the Universe Via a Multi-Agent Large Language Model System},
  booktitle = {Proceedings of the 14th International Joint Conference on Natural Language Processing and the 4th Conference of the Asia-Pacific Chapter of the Association for Computational Linguistics: System Demonstrations},
  pages     = {55--66},
  address   = {Mumbai, India},
  publisher = {Association for Computational Linguistics},
  month     = dec,
  year      = {2025},
  doi       = {10.18653/v1/2025.ijcnlp-demo.7},
  url       = {https://aclanthology.org/2025.ijcnlp-demo.7/}
}

@misc{openai2026gpt55,
  author       = {{OpenAI}},
  title        = {{GPT-5.5 System Card}},
  year         = {2026},
  month        = apr,
  howpublished = {\url{https://openai.com/index/gpt-5-5-system-card/}},
  note         = {Accessed: July 26, 2026}
}

@misc{landrum2015rdkit,
  author    = {Landrum, Greg and Tosco, Paolo and Kelly, Brian and Rodriguez, Ricardo and Cosgrove, David and Vianello, Riccardo and Gedeck, Peter and Jones, Gareth and Kawashima, Eisuke and Schneider, Nadine and Probst, D.},
  title     = {{RDKit}},
  year      = {2015},
  month     = jun,
  publisher = {Zenodo},
  doi       = {10.5281/zenodo.591637},
  url       = {https://doi.org/10.5281/zenodo.591637},
  note      = {Software}
}

@article{zhang2024amesp,
  author    = {Zhang, Yingfeng},
  title     = {{Amesp}: Atomic and Molecular Electronic Structure Program},
  journal   = {Electronic Structure},
  year      = {2024},
  volume    = {6},
  number    = {3},
  pages     = {037002},
  publisher = {IOP Publishing},
  doi       = {10.1088/2516-1075/ad5cb5}
}

@misc{mcp2025specification,
  author       = {{Model Context Protocol Contributors}},
  title        = {{Model Context Protocol Specification}},
  year         = {2025},
  month        = nov,
  howpublished = {\url{https://modelcontextprotocol.io/specification/2025-11-25}},
  note         = {Version 2025-11-25}
}

@inproceedings{zhang2024honeycomb,
  title     = {{HoneyComb}: A Flexible {LLM}-Based Agent System for Materials Science},
  author    = {Zhang, Huan and Song, Yu and Hou, Ziyu and Miret, Santiago and Liu, Bang},
  booktitle = {Findings of the Association for Computational Linguistics: EMNLP 2024},
  pages     = {3369--3382},
  year      = {2024},
  publisher = {Association for Computational Linguistics},
  doi       = {10.18653/v1/2024.findings-emnlp.192},
  url       = {https://aclanthology.org/2024.findings-emnlp.192/}
}

@article{pham2026chemgraph,
  title   = {{ChemGraph} as an Agentic Framework for Computational Chemistry Workflows},
  author  = {Pham, Thang D. and Tanikanti, Aditya and Ke{\c{c}}eli, Murat},
  journal = {Communications Chemistry},
  volume  = {9},
  number  = {1},
  pages   = {33},
  year    = {2026},
  doi     = {10.1038/s42004-025-01776-9},
  url     = {https://doi.org/10.1038/s42004-025-01776-9}
}

@inproceedings{do2019graph,
  title     = {Graph Transformation Policy Network for Chemical Reaction Prediction},
  author    = {Do, Kien and Tran, Truyen and Venkatesh, Svetha},
  booktitle = {Proceedings of the 25th ACM SIGKDD International Conference on Knowledge Discovery \& Data Mining},
  pages     = {750--760},
  year      = {2019},
  publisher = {ACM},
  doi       = {10.1145/3292500.3330958},
  url       = {https://doi.org/10.1145/3292500.3330958}
}

@article{narganes2023pwas,
  title   = {A Publication-Wide Association Study ({PWAS}), Historical Language Models to Prioritise Novel Therapeutic Drug Targets},
  author  = {Narganes-Carl{\'o}n, David and Crowther, Daniel J. and Pearson, Ewan R.},
  journal = {Scientific Reports},
  volume  = {13},
  pages   = {8366},
  year    = {2023},
  doi     = {10.1038/s41598-023-35597-4},
  url     = {https://doi.org/10.1038/s41598-023-35597-4}
}

@article{yan2025labelmix,
  title   = {Robust Chemical Reaction Condition Recommendations via Label Mix Strategy},
  author  = {Yan, Xin and Zhong, Haowen and Wang, Xiaoxue},
  journal = {Journal of Chemical Information and Modeling},
  volume  = {65},
  number  = {23},
  pages   = {12775--12785},
  year    = {2025},
  doi     = {10.1021/acs.jcim.5c02054},
  url     = {https://doi.org/10.1021/acs.jcim.5c02054}
}

@article{qu2026crisprgpt,
  title   = {{CRISPR-GPT} for Agentic Automation of Gene-Editing Experiments},
  author  = {Qu, Yuanhao and Huang, Kaixuan and Yin, Ming and Zhan, Kanghong and Liu, Dyllan and Yin, Di and Cousins, Henry C. and Johnson, William A. and Wang, Xiaotong and Shah, Mihir and Altman, Russ B. and Zhou, Denny and Wang, Mengdi and Cong, Le},
  journal = {Nature Biomedical Engineering},
  volume  = {10},
  pages   = {245--258},
  year    = {2026},
  doi     = {10.1038/s41551-025-01463-z},
  url     = {https://doi.org/10.1038/s41551-025-01463-z}
}

@inproceedings{varambally2026zephyrus,
  title     = {{Zephyrus}: An Agentic Framework for Weather Science},
  author    = {Varambally, Sumanth and Fisher, Marshall and Thakker, Jas and Chen, Yiwei and Xia, Zhirui and Jafari, Yasaman and Niu, Ruijia and Jain, Manas and Manivannan, Veeramakali Vignesh and Novack, Zachary and Han, Luyu and Eranky, Srikar and R{\"u}hling Cachay, Salva and Berg-Kirkpatrick, Taylor and Watson-Parris, Duncan and Ma, Yi-An and Yu, Rose},
  booktitle = {International Conference on Learning Representations},
  year      = {2026},
  url       = {https://openreview.net/forum?id=aVeaNahsID}
}

@misc{moss2025aicosmologist,
  title         = {The {AI} Cosmologist I: An Agentic System for Automated Data Analysis},
  author        = {Moss, Adam},
  year          = {2025},
  eprint        = {2504.03424},
  archivePrefix = {arXiv},
  primaryClass  = {astro-ph.IM},
  doi           = {10.48550/arXiv.2504.03424},
  url           = {https://arxiv.org/abs/2504.03424}
}

@article{souza2025predicting,
  title   = {Predicting Fluorescence Emission Wavelengths and Quantum Yields via Machine Learning},
  author  = {Souza, Rubens C. and Duarte, Julio C. and Goldschmidt, Ronaldo R. and Borges, Jr., Itamar},
  journal = {Journal of Chemical Information and Modeling},
  volume  = {65},
  number  = {7},
  pages   = {3270--3281},
  year    = {2025},
  doi     = {10.1021/acs.jcim.4c02403},
  url     = {https://doi.org/10.1021/acs.jcim.4c02403}
}

@inproceedings{jansen2024discoveryworld,
  title     = {{DiscoveryWorld}: A Virtual Environment for Developing and Evaluating Automated Scientific Discovery Agents},
  author    = {Jansen, Peter and C{\^o}t{\'e}, Marc-Alexandre and Khot, Tushar and Bransom, Erin and Dalvi Mishra, Bhavana and Majumder, Bodhisattwa Prasad and Tafjord, Oyvind and Clark, Peter},
  booktitle = {Advances in Neural Information Processing Systems},
  volume    = {37},
  pages     = {10088--10116},
  year      = {2024},
  doi       = {10.52202/079017-0324},
  url       = {https://proceedings.neurips.cc/paper_files/paper/2024/hash/13836f251823945316ae067350a5c366-Abstract-Datasets_and_Benchmarks_Track.html}
}

@inproceedings{starace2025paperbench,
  title     = {{PaperBench}: Evaluating {AI}'s Ability to Replicate {AI} Research},
  author    = {Starace, Giulio and Jaffe, Oliver and Sherburn, Dane and Aung, James and Chan, Jun Shern and Maksin, Leon and Dias, Rachel and Mays, Evan and Kinsella, Benjamin and Thompson, Wyatt and Heidecke, Johannes and Glaese, Amelia and Patwardhan, Tejal},
  booktitle = {Proceedings of the 42nd International Conference on Machine Learning},
  series    = {Proceedings of Machine Learning Research},
  volume    = {267},
  pages     = {56843--56873},
  year      = {2025},
  publisher = {PMLR},
  url       = {https://proceedings.mlr.press/v267/starace25a.html}
}

@inproceedings{wang2025sciver,
  title     = {{SciVer}: Evaluating Foundation Models for Multimodal Scientific Claim Verification},
  author    = {Wang, Chengye and Shen, Yifei and Kuang, Zexi and Cohan, Arman and Zhao, Yilun},
  booktitle = {Proceedings of the 63rd Annual Meeting of the Association for Computational Linguistics (Volume 1: Long Papers)},
  pages     = {8562--8579},
  year      = {2025},
  publisher = {Association for Computational Linguistics},
  doi       = {10.18653/v1/2025.acl-long.420},
  url       = {https://aclanthology.org/2025.acl-long.420/}
}

@misc{deepseekai2026deepseekv4,
  title         = {{DeepSeek-V4}: Towards Highly Efficient Million-Token Context Intelligence},
  author        = {{DeepSeek-AI} and others},
  year          = {2026},
  eprint        = {2606.19348},
  archivePrefix = {arXiv},
  primaryClass  = {cs.CL},
  doi           = {10.48550/arXiv.2606.19348},
  url           = {https://arxiv.org/abs/2606.19348}
}

@article{leung2014restriction,
  author  = {Leung, Nelson L. C. and Xie, Ni and Yuan, Wangzhang and Liu, Yang and Wu, Qunyan and Peng, Qian and Miao, Qian and Lam, Jacky W. Y. and Tang, Ben Zhong},
  title   = {Restriction of Intramolecular Motions: The General Mechanism behind {Aggregation-Induced Emission}},
  journal = {Chemistry---A European Journal},
  year    = {2014},
  volume  = {20},
  number  = {47},
  pages   = {15349--15353},
  doi     = {10.1002/chem.201403811}
}

@article{crespo2019exploring,
  author  = {Crespo-Otero, Rachel and Li, Quansong and Blancafort, Llu{\'i}s},
  title   = {Exploring Potential Energy Surfaces for Aggregation-Induced Emission---From Solution to Crystal},
  journal = {Chemistry---An Asian Journal},
  year    = {2019},
  volume  = {14},
  number  = {6},
  pages   = {700--714},
  doi     = {10.1002/asia.201801649}
}

@inproceedings{zheng2023judging,
  title     = {Judging {LLM}-as-a-Judge with {MT-Bench} and Chatbot Arena},
  author    = {Zheng, Lianmin and Chiang, Wei-Lin and Sheng, Ying and Zhuang, Siyuan and Wu, Zhanghao and Zhuang, Yonghao and Lin, Zi and Li, Zhuohan and Li, Dacheng and Xing, Eric P. and Zhang, Hao and Gonzalez, Joseph E. and Stoica, Ion},
  booktitle = {Advances in Neural Information Processing Systems},
  volume    = {36},
  pages     = {46595--46623},
  year      = {2023},
  url       = {https://proceedings.neurips.cc/paper_files/paper/2023/hash/91f18a1287b398d378ef22505bf41832-Abstract-Datasets_and_Benchmarks.html}
}

@article{jarvelin2002cumulated,
  title   = {Cumulated Gain-Based Evaluation of {IR} Techniques},
  author  = {J{\"a}rvelin, Kalervo and Kek{\"a}l{\"a}inen, Jaana},
  journal = {ACM Transactions on Information Systems},
  volume  = {20},
  number  = {4},
  pages   = {422--446},
  year    = {2002},
  doi     = {10.1145/582415.582418}
}

@inproceedings{yao2023react,
  title     = {{ReAct}: Synergizing Reasoning and Acting in Language Models},
  author    = {Yao, Shunyu and Zhao, Jeffrey and Yu, Dian and Du, Nan and Shafran, Izhak and Narasimhan, Karthik R. and Cao, Yuan},
  booktitle = {The Eleventh International Conference on Learning Representations},
  year      = {2023},
  url       = {https://openreview.net/forum?id=WE_vluYUL-X}
}

@misc{wang2025chemr,
  title         = {{Chem-R}: Learning to Reason as a Chemist},
  author        = {Wang, Weida and Chen, Benteng and Zhang, Di and Liu, Wanhao and Pu, Shuchen and Gao, Ben and Zeng, Jin and Wei, Xiaoyong and Yu, Tianshu and Sun, Shuzhou and Fu, Tianfan and Ouyang, Wanli and Bai, Lei and Li, Jiatong and Wang, Zifu and Li, Yuqiang and Zhang, Shufei},
  year          = {2025},
  eprint        = {2510.16880},
  archivePrefix = {arXiv},
  primaryClass  = {cs.CE},
  doi           = {10.48550/arXiv.2510.16880},
  url           = {https://arxiv.org/abs/2510.16880}
}

@misc{bai2025interns1,
  title         = {{Intern-S1}: A Scientific Multimodal Foundation Model},
  author        = {Bai, Lei and others},
  year          = {2025},
  eprint        = {2508.15763},
  archivePrefix = {arXiv},
  primaryClass  = {cs.LG},
  doi           = {10.48550/arXiv.2508.15763},
  url           = {https://arxiv.org/abs/2508.15763}
}

@misc{zou2026interns1pro,
  title         = {{Intern-S1-Pro}: Scientific Multimodal Foundation Model at Trillion Scale},
  author        = {Zou, Yicheng and others},
  year          = {2026},
  eprint        = {2603.25040},
  archivePrefix = {arXiv},
  primaryClass  = {cs.LG},
  doi           = {10.48550/arXiv.2603.25040},
  url           = {https://arxiv.org/abs/2603.25040}
}

@misc{openai2026codexloop,
  author       = {Bolin, Michael},
  title        = {Unrolling the {Codex} Agent Loop},
  year         = {2026},
  month        = jan,
  howpublished = {OpenAI technical article},
  url          = {https://openai.com/index/unrolling-the-codex-agent-loop/}
}

@inproceedings{liu2023geval,
  title     = {{G}-Eval: {NLG} Evaluation Using {GPT}-4 with Better Human Alignment},
  author    = {Liu, Yang and Iter, Dan and Xu, Yichong
               and Wang, Shuohang and Xu, Ruochen and Zhu, Chenguang},
  booktitle = {Proceedings of the 2023 Conference on Empirical Methods in Natural Language Processing},
  pages     = {2511--2522},
  address   = {Singapore},
  publisher = {Association for Computational Linguistics},
  month     = dec,
  year      = {2023},
  doi       = {10.18653/v1/2023.emnlp-main.153},
  url       = {https://aclanthology.org/2023.emnlp-main.153/}
}

@misc{wang2024mineru,
  author        = {Wang, Bin and others},
  title         = {{MinerU}: An Open-Source Solution for Precise Document Content Extraction},
  year          = {2024},
  eprint        = {2409.18839},
  archivePrefix = {arXiv},
  primaryClass  = {cs.CV},
  doi           = {10.48550/arXiv.2409.18839}
}

@article{peng2016restricted,
  author  = {Peng, Xing-Liang and Ruiz-Barragan, Sergi and Li, Ze-Sheng and Li, Quan-Song and Blancafort, Llu{\'i}s},
  title   = {Restricted Access to a Conical Intersection to Explain Aggregation Induced Emission in Dimethyl Tetraphenylsilole},
  journal = {Journal of Materials Chemistry C},
  year    = {2016},
  volume  = {4},
  number  = {14},
  pages   = {2802--2810},
  doi     = {10.1039/C5TC03322E}
}

@article{qian2017suppression,
  author  = {Qian, Hai and Cousins, Morgan E. and Horak, Erik H. and Wakefield, Audrey and Liptak, Matthew D. and Aprahamian, Ivan},
  title   = {Suppression of {Kasha's Rule} as a Mechanism for Fluorescent Molecular Rotors and Aggregation-Induced Emission},
  journal = {Nature Chemistry},
  year    = {2017},
  volume  = {9},
  number  = {1},
  pages   = {83--87},
  doi     = {10.1038/nchem.2612}
}

\clearpage
\appendix
\section{PhotoMechBench Construction}
\label{app:benchmark_construction}

Benchmark construction verifies molecular identity, converts source evidence
into structured hidden references, checks evidence links and mechanism
assignments, removes duplicate or contaminated cases, and retains cases after
expert review.

\subsection{Construction Overview}
\label{app:construction_overview}

\begin{figure*}[!t]
\centering
\IfFileExists{prism-uploads/bench_workflow.pdf}{%
  \includegraphics[width=0.86\textwidth]{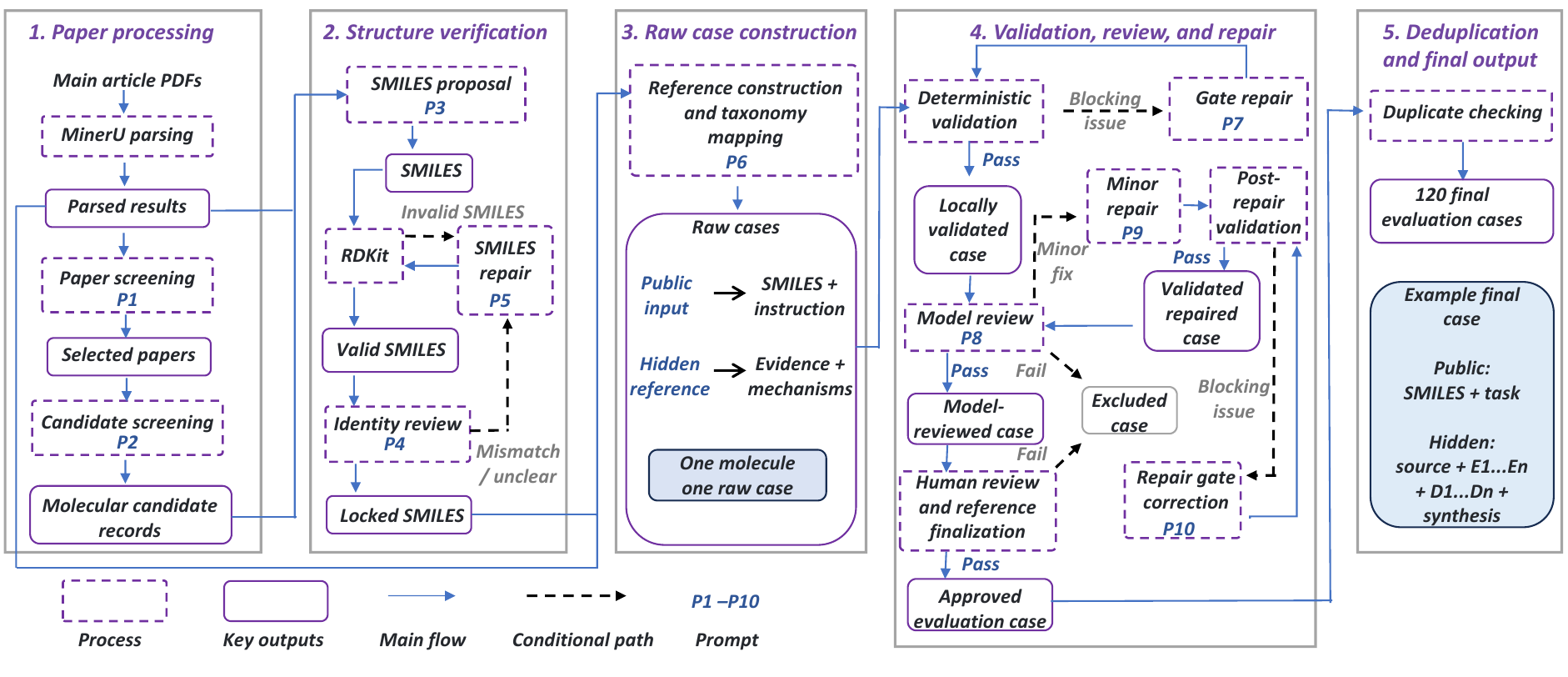}%
}{%
  \fbox{\parbox{0.8\textwidth}{\centering Figure placeholder: \texttt{prism-uploads/bench\_workflow.pdf}}}%
}
\caption{PhotoMechBench construction and quality-control workflow. Main-article PDFs are parsed and screened before molecular structures are proposed and verified. Source-grounded evidence and provisional mechanism annotations are then assembled into raw cases. Each case undergoes deterministic validation, model review, repair when required, and final human review before deduplication. Dashed purple boxes denote processing steps, solid boxes denote key outputs, blue arrows show the main flow, and black dashed arrows show conditional paths. P1--P10 identify the prompt-assisted tasks detailed in Section~\ref{app:prompt_templates}.}
\label{fig:benchmark_construction_workflow}
\end{figure*}

Each PhotoMechBench case was constructed from one molecule and its corresponding source paper. The construction pipeline converted each paper--molecule pair into a public input and a hidden reference. The public input contained a verified SMILES string, while the hidden reference contained source-grounded evidence and standardized mechanism annotations.
Figure~\ref{fig:benchmark_construction_workflow} summarizes the construction pipeline, its intermediate artifacts, and its conditional repair paths. The workflow is organized into five high-level blocks. The following subsections separately specify the internal steps for taxonomy annotation, validation, and human finalization.

The whole construction process started from the main article PDFs and consisted of seven parts:

\begin{enumerate}
\item \textbf{MinerU parsing, paper screening, and candidate extraction.}
MinerU parsed the main article PDFs into structured text and associated images. The parsed papers were screened to determine whether they contained identifiable molecules and relevant photophysical evidence. Because one paper could study several molecules, each suitable molecule was recorded separately as a candidate for an individual case.

\item \textbf{SMILES proposal and molecular identity confirmation.}
A provisional SMILES was proposed for each molecular candidate using structural information from the source paper. The proposed structure was checked for chemical validity and compared with the molecular structure reported in the paper. Only candidates with a verified molecular identity proceeded to record construction.

\item \textbf{Raw-record construction.}
Each candidate with a verified SMILES was converted into a structured raw record. The record contained the public SMILES-only input, source-reported experimental or computational observations, mechanism interpretations, supporting evidence, and evidence provenance. At this stage, mechanism assessments remained provisional.

\item \textbf{Mechanism taxonomy and reference annotation.}
The source-reported interpretations in each raw record were mapped to a fixed pool of 11 mechanism families. Mechanisms supported by the source paper were assigned \emph{primary}, \emph{co-primary}, or \emph{secondary} roles according to their contribution to the reported explanation. These roles determined the gains used during evaluation. Mechanisms that were rejected or remained underdetermined were retained for audit but were not included in the final reference set.

\item \textbf{Deterministic validation, model review, and repair.}
Each provisional record was checked for structural validity, schema consistency, source grounding, and valid links between evidence and mechanism assessments. A separate model-review pass examined scientific and semantic consistency without access to the preceding generation history. Correctable problems were repaired and checked again, while records that could not be verified were excluded.

\item \textbf{Human review and final case formation.}
Two human reviewers checked the verified SMILES, extracted evidence, mechanism-family assignments, and annotation roles against the source paper. They revised, added, or removed proposed annotations when needed and made the final case-level decisions. The approved mechanism labels and roles, together with their fixed gains, formed the hidden reference $\mathcal{R}_i$.

\item \textbf{Duplicate checking and final collection.}
Reviewed cases were compared using their source and molecular identity information. Duplicate cases were removed, and only cases that passed the required validation and human review were retained in the final benchmark.
\end{enumerate}

These seven operational parts implement the three construction stages described in the main paper. Candidate discovery covers paper parsing, screening, and molecule extraction. Record construction covers molecular identity verification and the creation of a source-grounded raw record. Case annotation maps the reported interpretations to the mechanism taxonomy, assigns their roles, and forms the final hidden reference. Validation and human review serve as quality-control procedures across record construction and case annotation.

The resulting data flow is
\begin{center}
\small
source paper $\rightarrow$ molecular candidate $\rightarrow$ verified SMILES\\
$\rightarrow$ raw record $\rightarrow$ reference annotation\\
$\rightarrow$ reviewed evaluation case.
\end{center}
Each final case contains a verified SMILES $x_i$ and a hidden reference
$\mathcal{R}_i=\{(m,r,g)\}$. Only $x_i$ and the common task instruction are provided to evaluated systems during inference. The source paper, raw evidence record, and reference annotations remain hidden.

The automated construction and review workflow used ten prompts. All prompts used GPT-5.5~\citep{openai2026gpt55}, referred to below as the Model. The Model was accessed through OpenAI's official API with the temperature set to 0. Each prompt defined its input, task, constraints, and output format. Model outputs were treated as intermediate proposals rather than final benchmark annotations. Section~\ref{app:prompt_templates} collects the prompt specifications, with one separately labeled listing per task.
\subsection{MinerU Parsing, Paper Screening, and Candidate Extraction}
\label{app:candidate_discovery}

PDF parsing used the official MinerU Open API through the MinerU
SDK~\citep{wang2024mineru}. MinerU used the VLM parser in
\texttt{precision\_extract} mode. It processed the complete English document,
enabled formula and table extraction, and did not request additional OCR.

This stage took the main article PDFs as input. The goal was to identify
papers suitable for raw case construction and candidate molecules within
those papers.

MinerU converted each PDF into structured Markdown and associated images.
The parsed materials contained the article text and, when available,
captions, tables, formulas, page information, and extracted figures. These
materials provided the source information used throughout the subsequent
construction process. Papers that could not be parsed did not proceed.

Not every parsed paper contained enough relevant information for raw case
construction. The Model therefore screened each paper before candidate
extraction. Only papers that passed this screening proceeded.

Because one paper could study several molecules, each suitable molecule was
recorded as a separate candidate. The molecular label and the source
information needed to identify each candidate were also recorded. This
separation prevented the identity or evidence of one molecule from being
assigned to another. Only candidates that could be linked to a specific
molecular structure proceeded to SMILES proposal.

Paper suitability was evaluated with the paper-screening prompt in
Listing~\ref{lst:prompt_paper_screening}. Molecules within accepted papers
were separated into candidate records using the candidate-screening prompt
in Listing~\ref{lst:prompt_candidate_screening}.

\subsection{SMILES Proposal and Molecular Identity Confirmation}
\label{app:smiles_verification}

The input to this stage was one molecular candidate record, the parsed source
paper, and any selected structure images. The goal was to obtain and lock one
chemically valid SMILES that represented the target molecule.

For each candidate, the Model proposed a provisional SMILES using information
from the source paper. When the source information was insufficient, the
Model returned no SMILES rather than assigning an uncertain structure.

RDKit~\citep{landrum2015rdkit} parsed and sanitized each proposed SMILES. Valid
structures were converted into canonical SMILES and rendered as standardized
2D structures. These checks established chemical validity but did not confirm
that the proposed structure represented the target molecule.

The Model therefore compared each generated structure with the corresponding
molecular structure shown in the paper. The source structure and the RDKit
structure were presented together for visual comparison.

A proposal that failed validation or identity review could be revised once
when the source information supported a correction. The revised proposal then
underwent the same RDKit checks and identity review. Candidates that remained
unresolved were excluded. Only confirmed structures were locked for raw case
construction, and the locked SMILES could not be changed during later stages.

The Model generated a provisional structure with the SMILES-proposal prompt
in Listing~\ref{lst:prompt_smiles_proposal}. It then applied the
molecular-identity review prompt in
Listing~\ref{lst:prompt_identity_review}. When the review supported a bounded
correction, the Model used the SMILES-repair prompt in
Listing~\ref{lst:prompt_smiles_repair}.

\subsection{Raw-Record Construction}
\label{app:raw_case_construction}

The input to this stage consisted of the case identifier, locked SMILES,
source article metadata, target molecule context, exact public input, parsed
source paper, and fixed mechanism vocabulary.

The goal was to construct one raw case for each verified molecular candidate.
The vocabulary constrained the available mechanism labels but did not
predetermine which mechanisms applied. Multiple mechanism families could be
assigned to the same molecule when supported by the source evidence.

The output was one structured JSON record containing a public input and a
hidden reference. Listing~\ref{lst:raw_case_example} shows its abbreviated
structure.

\begin{paperlisting}{lst:raw_case_example}{Abbreviated raw case JSON.}
{
"case_id": "EXAMPLE_001",
"version": "0.4",
"track": "reference-alignment",

"public_input": {
"molecule": {
"structure": {
"format": "smiles",
"value": "<locked SMILES>"
}
},
"task":
"<canonical SMILES-only task>"
},

"hidden_reference": {
"source_article": {
"candidate_id": "...",
"doi": "...",
"title": "...",
"molecule_label": "..."
},

"reference_evidence_units": [
  {
    "evidence_id": "E1",
    "claim": "...",
    "mechanistic_interpretation":
      "...",
    "mechanism_links": [
      "RIM_RIR_RIV"
    ],
    "evidence_accessibility":
      "...",
    "source_span": "...",
    "paper_quote": "..."
  }
],

"reference_diagnosis_units": [
  {
    "diagnosis_id": "D01",
    "mechanism": "RIM_RIR_RIV",
    "context": "...",
    "reference_status":
      "supported",
    "expert_conclusion": "...",
    "supporting_evidence_ids": [
      "E1"
    ],
    "diagnosis_role": "primary"
  },
  {
    "diagnosis_id": "D02",
    "mechanism":
      "FINAL_EVIDENCE_GROUNDED_DIAGNOSIS",
    "context": "...",
    "reference_status":
      "supported",
    "expert_conclusion": "...",
    "supporting_evidence_ids": [
      "E1"
    ],
    "diagnosis_role":
      "final_synthesis"
  }
]

}
}
\end{paperlisting}

The public input contained only the locked SMILES and the common task
instruction. It did not contain the molecular name, source paper, DOI,
experimental results, or reference mechanisms. This prevented source
information and reference answers from being exposed to the evaluated system.

The hidden reference was withheld during evaluation. Its evidence units
recorded experimental or computational findings, their locations in the
paper, their relevance to photophysical mechanisms, and supporting
quotations. Its diagnosis units linked each mechanism assessment to the
relevant evidence identifiers.

Each mechanism assessment used one of the three evidence statuses defined in
Section~\ref{app:mechanism_taxonomy}. Supported mechanisms could be assigned
primary, co-primary, or secondary roles according to their contribution to
the overall explanation. Each case also contained the reserved final-synthesis
unit described in the same section.

The structured record was generated with the reference-construction prompt
in Listing~\ref{lst:prompt_reference_construction}.

\subsection{Mechanism Taxonomy and Reference Annotation}
\label{app:mechanism_taxonomy}

This stage converted the source-specific interpretations in each raw record into standardized reference annotations. Its input was a structured raw record containing the verified SMILES, source-grounded evidence units, and the mechanism interpretations reported in the paper. Its output was a provisional family-level annotation for each interpretation. These annotations were finalized through the human review described in Section~\ref{app:human_review}.

\paragraph{Mechanism taxonomy.}
The taxonomy contains 11 mechanism families. The family list was fixed before candidate discovery and was used for all cases. It serves as an operational vocabulary for evaluation rather than a claim that photophysical processes are mutually exclusive. A case may therefore contain several families when the source paper presents them as distinct contributing mechanisms.

The taxonomy was developed from literature on fluorescence and
aggregation-induced emission~\citep{lakowicz2006principles,leung2014restriction,mei2015aggregation,crespo2019exploring}.
Work on charge transfer, aggregate excited states, and spin-dependent
processes further informed its scope~\citep{grabowski2003structural,hestand2018expanded,penfold2018spin}.
Table~\ref{tab:mechanism_taxonomy} gives the operational scope of each
family. The cited studies are representative rather than exhaustive.

\begin{table*}[t]
\centering
\small
\renewcommand{\arraystretch}{1.05}
\caption{Operational taxonomy used to standardize source-reported photophysical mechanisms. Overlapping families may be assigned to the same case when the source paper supports distinct contributions from each.}
\label{tab:mechanism_taxonomy}
\begin{tabular}{@{}>{\raggedright\arraybackslash}p{0.19\textwidth}>{\raggedright\arraybackslash}p{0.73\textwidth}@{}}
\toprule
\textbf{Mechanism family} & \textbf{Operational scope} \\
\midrule
RIM/RIR/RIV &
Restriction of intramolecular motion, rotation, or vibration. This family is used when the source attributes emission changes to the suppression of motion-mediated nonradiative decay~\citep{leung2014restriction,mei2015aggregation}. \\

PACKING/HOST MATRIX &
Crystal packing, confinement, viscosity, matrix rigidity, or related environmental effects. This family is used when the surrounding medium or intermolecular arrangement is itself part of the reported explanation~\citep{crespo2019exploring,guan2021what}. \\

HOST--GUEST &
Specific host--guest association, inclusion, encapsulation, or doping interactions. The family applies when the source treats the interaction between the host and guest as a causal part of the photophysical mechanism. \\

ICT/TICT/CT &
Intramolecular charge transfer, twisted intramolecular charge transfer, or another explicitly assigned charge-transfer state~\citep{grabowski2003structural,hestand2018expanded}. \\

ESIPT/PT &
Excited-state intramolecular or intermolecular proton transfer, or another photoinduced proton-transfer pathway~\citep{ghiggino1986effect}. \\

PET/ET &
Photoinduced electron transfer or another explicitly reported electron-transfer pathway. A charge-transfer state alone is assigned to ICT/TICT/CT unless the source also identifies an electron-transfer process. \\

EXCITON/EXCIMER &
Excitonic coupling, H- or J-type aggregate interactions, excimer or exciplex formation, and related aggregate excited states~\citep{hestand2018expanded}. \\

RADIATIVE/STATE BALANCE &
Changes in radiative rates, oscillator strengths, excited-state ordering, or competition among emissive and non-emissive states. This family is assigned only when the rate or state balance is an explicit part of the source interpretation~\citep{lakowicz2006principles}. \\

TRIPLET/METAL/ET &
Triplet-state, intersystem-crossing, metal-associated, or related energy-transfer pathways. The family covers mechanisms in which these states or processes play an explicit role in the reported explanation~\citep{penfold2018spin}. \\

RACI/CI &
Conical-intersection-mediated nonradiative decay or restricted access to a conical intersection~\citep{crespo2019exploring,peng2016restricted}. \\

SOKR/ANTI-KASHA &
Suppression of Kasha's rule, anti-Kasha emission, or emission involving a higher excited state~\citep{qian2017suppression}. \\
\bottomrule
\end{tabular}
\end{table*}

\paragraph{Family mapping.}
The annotation step examined each source-reported interpretation together with its linked evidence. It proposed a mechanism family, an evidence status, and a source-grounded rationale. A structural motif alone was not sufficient for assigning a family. The interpretation had to be stated in the paper or supported by the evidence chain extracted from that paper.

Different terms describing the same process were mapped to one family. When several passages supported the same family, they were consolidated into one family-level annotation while retaining all associated evidence links. One interpretation could contribute to more than one family only when the source paper explicitly described separate mechanistic contributions. This rule prevented a single statement from being expanded into unsupported labels.

\paragraph{Reference status.}
Each mechanism assessment received one of three statuses:
\begin{itemize}
\item \texttt{supported}: affirmative evidence was present in the source paper;
\item \texttt{weakened\_or\_rejected}: the mechanism was considered but
contradicted or disfavored by the reported evidence; and
\item \texttt{underdetermined}: the evidence was insufficient for either
conclusion.
\end{itemize}

Only supported mechanisms were eligible for the benchmark reference set. Rejected and underdetermined mechanisms were retained in the audit record. They were not treated as reference answers and received no evaluation gain.

\paragraph{Role assignment and reference formation.}
Each supported family received one source-paper role. A \emph{primary} mechanism was presented as the central explanation. A \emph{co-primary} mechanism was presented as jointly central with at least one other mechanism. A \emph{secondary} mechanism was supported but played an auxiliary or modifying role. Roles reflected the interpretation of the source paper rather than annotation confidence or the number of supporting passages.

Primary and co-primary mechanisms receive a gain of 2, while secondary mechanisms receive a gain of 1:
\[
g(r)=
\left\{
\begin{array}{ll}
2, & r\in\{\mathrm{primary},\mathrm{co\mbox{-}primary}\},\\
1, & r=\mathrm{secondary}.
\end{array}
\right.
\]

The provisional reference set for case \(i\) was therefore
\[
\widetilde{\mathcal{R}}_i =
\left\{
(m,r,g(r))
\;\middle|\;
m\ \mbox{has status }\mbox{\texttt{supported}}
\right\}.
\]
All supported families were retained instead of reducing the case to a single label. The gain represents the role of a mechanism in the source paper. It is not a probability, confidence score, or claim of mechanistic truth.

Each raw record also contained a reserved final-synthesis unit labeled
\begin{center}
\texttt{FINAL\_EVIDENCE\_GROUNDED\_DIAGNOSIS}.
\end{center}
This unit summarized the supported mechanisms, weakened alternatives,
unresolved questions, and validation needs. It was used for auditing and was
not treated as a twelfth mechanism family.

The annotation tool produced only provisional family mappings and roles. The human reviewers checked these proposals against the source paper before the approved annotations were entered into the final hidden reference \(\mathcal{R}_i\), as described in Section~\ref{app:human_review}.

\begin{figure*}[!p]
\centering
\begin{minipage}{0.88\textwidth}
\makebox[0pt][l]{%
  \raisebox{0.52\linewidth}[0pt][0pt]{\hspace{-2.2em}\textbf{(a)}}%
}%
\IfFileExists{prism-uploads/Labels.pdf}{%
  \includegraphics[page=1,width=\linewidth]{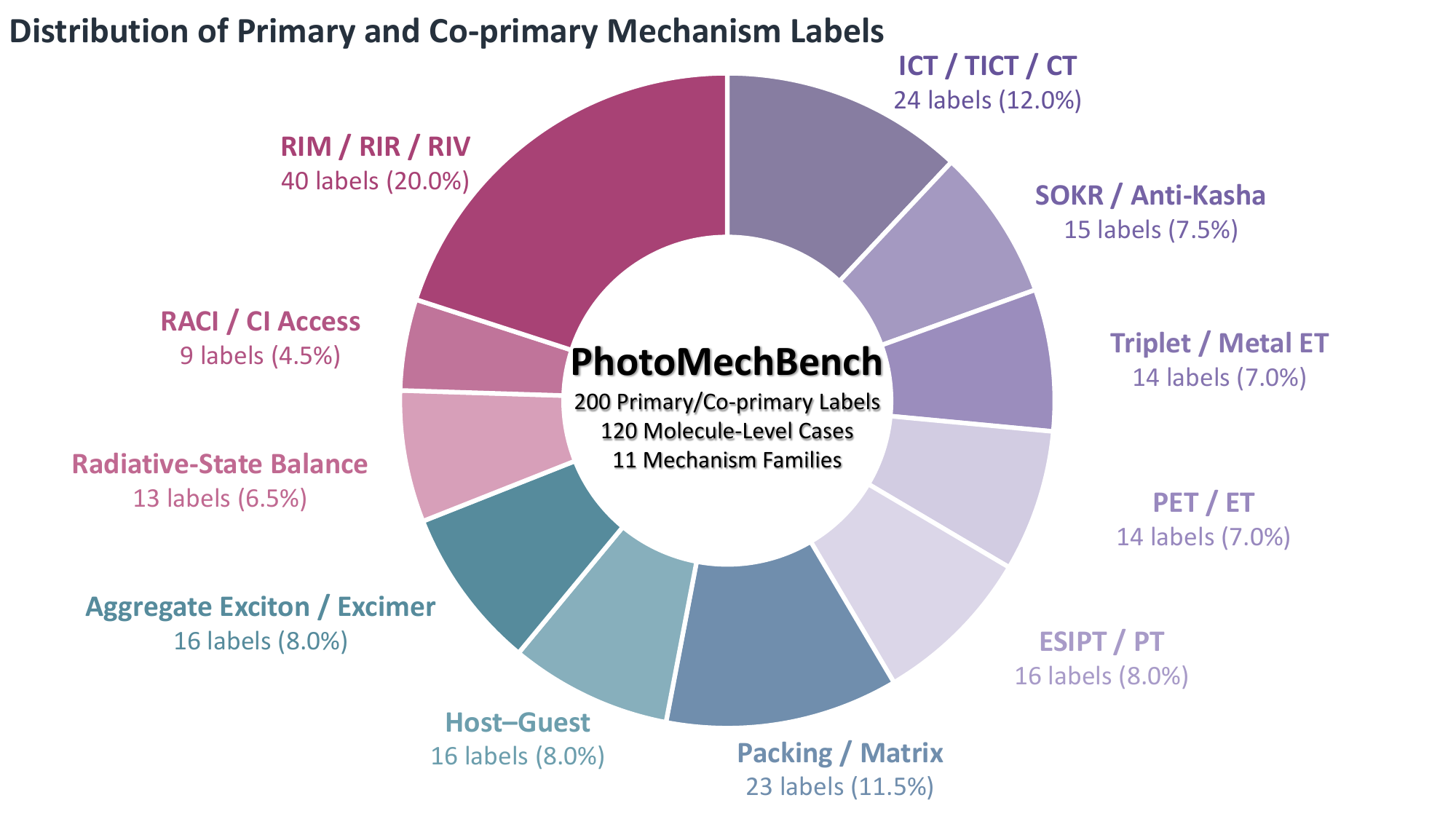}%
}{%
  \fbox{\parbox{0.9\linewidth}{\centering Figure placeholder: \texttt{prism-uploads/Labels.pdf}, page 1}}%
}
\end{minipage}

\vspace{0.4em}
\begin{minipage}{0.88\textwidth}
\makebox[0pt][l]{%
  \raisebox{0.52\linewidth}[0pt][0pt]{\hspace{-2.2em}\textbf{(b)}}%
}%
\IfFileExists{prism-uploads/Labels.pdf}{%
  \includegraphics[page=2,width=\linewidth]{prism-uploads/Labels.pdf}%
}{%
  \fbox{\parbox{0.9\linewidth}{\centering Figure placeholder: \texttt{prism-uploads/Labels.pdf}, page 2}}%
}
\end{minipage}
\caption{\textbf{Mechanism-label composition and representative multi-mechanism annotations in PhotoMechBench.} (a) Distribution of the 200 primary and co-primary reference labels across 120 molecule-level cases and 11 mechanism families. Percentages are computed over labels rather than cases because one case may contain multiple primary or co-primary mechanisms. Secondary labels are excluded from this panel, and the distribution reflects the retained source literature rather than artificial class balancing. (b) Representative reference annotations for 16 molecule-level cases. Rows denote molecules, columns denote mechanism families, and marker styles indicate primary, co-primary, and secondary roles. The bars on the right show the number of supported mechanisms in each case. These examples illustrate mechanism co-occurrence and role assignment rather than dataset-wide frequency.}
\label{fig:mechanism_label_composition}
\end{figure*}

Figure~\ref{fig:mechanism_label_composition} summarizes the resulting label
composition and representative multi-mechanism annotations.

\subsection{Deterministic Validation, Model Review, and Repair}
\label{app:case_validation}

The inputs to this stage were the provisional raw case, locked structure
record, parsed source paper, and an image comparing the source and RDKit
structures. The goal was to retain only cases that satisfied the required
structural, source, and scientific constraints. Deterministic validation
checked explicit rules, while independent review evaluated scientific and
semantic consistency. To reduce systematic bias and self-confirmation, each
case that passed deterministic validation was reviewed independently of the
preceding construction process. Correctable problems identified during
validation or review were repaired and checked again.

Deterministic validation first checked the provisional raw case against the
locked structure record and parsed source paper. The program checked the JSON
structure, required fields, public input boundary, locked SMILES, chemical
validity, mechanism vocabulary, identifiers, and links between evidence and
diagnosis units. These checks were performed programmatically because they
followed explicit rules.

The program also checked every supporting quotation against the parsed source
text. A continuous match after text normalization passed automatically. An
approximate match was recorded in the local validation report as a
nonblocking warning. A quotation that could not be located was treated as a
blocking issue.

When deterministic validation identified a correctable blocking issue, one
repair attempt was allowed. Using the deterministic gate repair prompt in
Listing~\ref{lst:prompt_deterministic_gate_repair}, the Model received the
current raw case, validation report, locked structure, and parsed source
paper. It was instructed to correct only the reported issues, preserve the
protected fields, and not invent evidence or quotations. The revised case
then underwent deterministic validation again. Cases that still failed
validation did not proceed to independent review.

Only cases that passed deterministic validation underwent independent
review. Using the prompt in Listing~\ref{lst:prompt_independent_review}, the
Model assessed the completed case without access to its generation or repair
history. The Model received only the following three case artifacts:

\begin{enumerate}
\item the structured raw case JSON;
\item the parsed source paper; and
\item an image showing the source structure beside the RDKit structure.
\end{enumerate}

The Model was instructed not to regenerate the case or use external
information. This separation encouraged the Model to evaluate the completed
case against the source evidence rather than confirm the reasoning used
during construction.

The independent review examined molecular identity, source grounding,
mechanism assessments, and the final synthesis. It addressed scientific and
semantic errors that could not be detected through deterministic checks
alone.

The independent review returned one of three decisions: \texttt{PASS},
\texttt{NEEDS\_MINOR\_FIX}, or \texttt{FAIL\_OR\_REBUILD}. A case received
\texttt{PASS} only when it was reliable and required no correction. The
decision determined whether the case was accepted, sent for minor repair, or
excluded.

A \texttt{NEEDS\_MINOR\_FIX} decision invoked the minor repair prompt in
Listing~\ref{lst:prompt_minor_repair}. The Model applied the required
corrections from the independent review report.

The repaired case then underwent deterministic validation. If this
validation identified a remaining correctable blocking issue, one correction
was allowed using the repair gate prompt in
Listing~\ref{lst:prompt_repair_gate_correction}. The corrected case underwent
deterministic validation again. Only cases that passed validation proceeded
to independent review again. Cases classified as
\texttt{FAIL\_OR\_REBUILD} or cases that still lacked sufficient verification
after repair were excluded.

Listings~\ref{lst:prompt_deterministic_gate_repair}--%
\ref{lst:prompt_repair_gate_correction} provide the four prompt
specifications used by this validation, review, and repair stage.

\subsection{Human Review and Final Case Formation}
\label{app:human_review}

Two human reviewers participated in the review. One is a PhD researcher in computer science. The other is a PhD researcher in materials physics. The review was conducted over approximately two months. Approximately 30 of the 120 cases were first used to calibrate the review protocol. This calibration aligned the mechanism-family boundaries and the definitions of \emph{primary}, \emph{co-primary}, and \emph{secondary}. The resulting annotation guideline was fixed before the full independent review.

The two reviewers then examined all 120 cases independently. They checked each verified SMILES against the molecular identity reported in the source paper. They checked each evidence unit against its cited source passage. They checked the mechanism-family mapping for each interpretation. They also checked the role assigned to each supported mechanism. Model-generated annotations were treated only as proposals.

The independent decisions were compared after review. All disagreements were discussed with reference to the source paper. Final decisions were reached by consensus. Only agreed mechanism labels and roles were entered into the hidden reference. The approved annotations formed the final reference \(\mathcal{R}_i\). The verified SMILES \(x_i\) and \(\mathcal{R}_i\) formed the final evaluation case. The source paper and evidence record were not available during inference.

\subsection{Duplicate Checking and Final Collection}
\label{app:duplicate_checking}

Only cases with a final decision of \texttt{PASS} were eligible for the final
collection. Eligible cases were compared using normalized DOIs, normalized
molecular labels, and canonical SMILES. Cases with identical values for all
three fields were treated as duplicates, and only one reviewed case was
retained from each duplicate group.

The final collection contained 120 raw cases. Each case represented one
molecule and contained a verified SMILES, evidence traced to its source paper,
and reviewed photophysical mechanism assessments.

\raggedbottom
\section{Task and Evidence Evaluation Specification}
\label{app:evaluation_specification}

\subsection{Inference Input and Output Schemas}
\label{app:inference_schema}

All evaluated systems received the input template in
Listing~\ref{lst:inference_input_schema} and returned predictions using the
output template in Listing~\ref{lst:inference_output_schema}.

\begin{paperlisting}{lst:inference_input_schema}{Inference input schema.}
{
"system_prompt":
"You are a molecular photophysics reasoning agent. Use the verified SMILES as the only case-specific scientific input. Infer and rank exactly three distinct mechanisms from the fixed mechanism pool. For each prediction, provide case-specific evidence, claim status, limitations, and validation needs. Do not use source papers, hidden references, measurements, molecule-name lookup, web search, or external databases. Do not invent experimental or computational results.",

"case_input": {
"smiles": "verified molecular SMILES"
},

"mechanism_pool": [
"RIM_RIR_RIV",
"PACKING_HOST_MATRIX_CONFINEMENT",
"HOST_GUEST_INTERACTION",
"ICT_TICT_CT",
"ESIPT_PT",
"PET_ET",
"AGGREGATE_EXCITON_EXCIMER",
"RADIATIVE_RATE_STATE_BALANCE",
"TRIPLET_METAL_ENERGY_TRANSFER",
"RACI_CI_ACCESS",
"SOKR_ANTI_KASHA"
],

"task_prompt":
"Infer and rank the three most plausible distinct mechanisms. For each mechanism, report the supporting evidence, the connection between the evidence and the mechanism, the evidence boundary, remaining limitations, and further validation needs.",

"required_output": {
"mechanism_predictions":
"exactly three ranked predictions"
}
}
\end{paperlisting}

\begin{paperlisting}{lst:inference_output_schema}{Inference output schema. The prediction object is repeated exactly three times with distinct mechanism labels and ranks 1, 2, and 3.}
{
"mechanism_predictions": [
{
"label":
"one label from the fixed 11-family mechanism pool",

  "rank": 1,

  "confidence": 0.0,

  "claim_status":
    "supported | proxy_supported | candidate_requires_validation | underdetermined_candidate | weakened",

  "support_strength":
    "strong | partial | weak_or_proxy | unsupported",

  "evidence": [
    {
      "finding":
        "case-specific observation",

      "warrant":
        "why the observation supports this mechanism",

      "boundary":
        "what the observation cannot establish"
    }
  ],

  "limitations": [
    "remaining limitation"
  ],

  "validation_needed": [
    "additional evidence or experiment needed"
  ]
}

]
}
\end{paperlisting}

\subsection{MechRubric Specification}
\label{app:mechrubric}

MechRubric was fixed before evaluation and applied uniformly to all systems. It defines mechanism-specific evidence criteria for all 11 mechanism families. Evidence receives a score of 1 when it provides case-specific and mechanism-matched support. A score of 0.5 denotes a case-specific but incomplete proxy with an explicit evidence boundary, while 0 denotes absent, generic, mismatched, or invalid support. Proposed follow-up experiments alone are not treated as evidence. Representative scoring examples are provided in Section~\ref{app:mechrubric_examples}; the complete machine-readable rubric is distributed with the released code.

\subsection{LLM-as-a-Judge Protocol}
\label{app:llm_judge}

We used DeepSeek-V4-Flash (preview) as the fixed evidence-support judge for all evaluated systems~\citep{deepseekai2026deepseekv4}. The decoding parameters were set to temperature \(0.0\), top-\(p\) \(1.0\), and an output budget of at least 900 tokens per request. Each predicted mechanism was judged independently using the submitted prediction and the MechRubric entry for that mechanism family. Listing~\ref{lst:judge_system_prompt} gives the fixed system prompt, and Listing~\ref{lst:judge_user_template} gives the user-message template.

\begin{paperlisting}{lst:judge_system_prompt}{System prompt used for evidence-support judging.}
You are judging whether an agent's evidence supports one predicted AIE or
photophysical mechanism label.

You will receive:

* predicted_mechanism: one ranked mechanism prediction with label, confidence,
  and evidence text supplied by the agent
* mechanism_rubric: the rubric for that predicted label only
* support_score_scale: 1.0 strong, 0.5 partial, 0.0 unsupported

Task:
Score evidence support for the predicted label. Do not decide whether the
mechanism is the hidden true mechanism. Do not reward generic field knowledge
unless it is connected to case-specific structural, computational, experimental,
or tool-derived evidence. Do not add new scientific evidence.

Important calibration:

* A cautious boundary sentence is not evidence by itself. It can prevent
  overclaiming, but it must not raise evidence_support_score unless paired with
  a case-specific finding and mechanism-specific warrant.
* Do not give 0.5 merely because the agent says "rotatable bond", "donor-
  acceptor motif", "aromatic rings", "AIE commonly involves RIM", or "requires
  validation". Template-like SMILES motif claims with no mechanism-specific
  warrant should score 0.0.
* A 0.5 score requires all three: case-specific finding, mechanism-specific
  warrant, and explicit boundary. Tool-derived evidence ledger observations,
  dimer/contact/packing proxies, torsion/brightness proxies, orbital/charge
  proxies, or structured finding-warrant-boundary arguments can satisfy this
  when they match the predicted label.
* For AGGREGATE_EXCITON_EXCIMER in a structure-only or low-cost-tool setting,
  case-specific pi-stacking/contact/dimer/aggregation propensity, packing
  artifact, or solid-state proxy evidence can justify 0.5 when the boundary
  clearly says no excimer band, aggregate spectrum, lifetime, or dimer excited-
  state calculation was observed. Such proxy evidence should not receive 1.0.
* Proposed follow-up experiments or validation_needed entries are not support.
  They only describe missing evidence and claim boundaries.

Return exactly one JSON object. Do not include markdown, prose before/after the
JSON, bullet points, or extra keys.

JSON schema:
{
"evidence_support_score": 0.0 | 0.5 | 1.0,
"rationale": "short reason grounded in the supplied evidence and rubric"
}
\end{paperlisting}

\begin{paperlisting}{lst:judge_user_template}{User-message template supplied to the judge. Angle-bracketed fields are populated for each mechanism prediction.}
{
"mechanism_evidence_rubric_version": "v2",
"support_score_scale": {
"0.0": "unsupported",
"0.5": "partially supported",
"1.0": "strongly supported"
},
"predicted_mechanism": {
"prediction_id": "<prediction_id>",
"label": "<predicted mechanism label>",
"confidence": "<confidence>",
"claim_status": "<claim status>",
"support_strength": "<support strength>",
"evidence_support": "<submitted support description>",
"evidence": [
"<evidence item 1>",
"<evidence item 2>",
"<evidence item 3>"
]
},
"mechanism_rubric": {
"mechanism_meaning": "<definition>",
"strong_evidence": ["<criteria for 1.0>"],
"partial_evidence": ["<criteria for 0.5>"],
"unsupported_or_invalid": ["<criteria for 0.0>"],
"typical_tools_or_proxies": ["<relevant tools or proxies>"]
}
}
\end{paperlisting}

Judge responses were first parsed as complete JSON objects. If direct parsing failed, the parser attempted to recover JSON from a fenced code block and then from the first balanced JSON object in the response. The recovered value was required to be an object, and the evidence-support score could be read from \texttt{evidence\_support\_score} or a supported alias, including within a nested result, judgment, or assessment object. The score was converted to a finite numeric value and accepted only when it was exactly \(0.0\), \(0.5\), or \(1.0\). Valid responses were normalized to the canonical \texttt{evidence\_support\_score} and \texttt{rationale} fields.

For each mechanism prediction, an invalid output format or unrecoverable JSON response triggered up to three additional judge requests, for at most four judge-level attempts in total. Within each request, network timeouts, rate-limit errors, and server-side errors were retried up to two additional times. If all applicable retries were exhausted, the evaluation was marked as failed and an error was raised; failed evaluations were not silently assigned an evidence-support score of zero.

\subsection{Human Validation of Evidence Judgments}
\label{app:judge_validation}

We evaluated the reliability of the LLM judge on 30 of the 120 benchmark cases, corresponding to 25\% case coverage. Human reviewers independently reassessed all three mechanism predictions for each selected case using the same MechRubric criteria and the same 0/0.5/1 evidence-support scale, resulting in 90 prediction-level judgments. The human assessments and LLM judge scores agreed on 85\% of these judgments. This result provides an empirical check on the use of the LLM judge for benchmark-scale evidence evaluation.

\section{\textsc{MechCAL} Implementation Details}
\label{app:mechcal_implementation}

The main text describes the workflow and agent roles. This section provides
only the prompt templates, stopping conditions, and execution settings required
for reproducibility.

\subsection{Prompt Templates}
\label{app:mechcal_prompts}

The six logical operations in \textsc{MechCAL} use five shared system-prompt templates. \texttt{Planner.SelectRoutes} and \texttt{Planner.Update} share the same Planner prompt and are distinguished by the \texttt{stage} field. The Macro and Microscopic Evidence Workers share separate execution-planning and evidence-reporting prompts; their behavior is determined by \texttt{agent\_name}, the selected capability card, and the corresponding tool result. All user messages are serialized as compact JSON and sent directly under the \texttt{user} role without an additional natural-language wrapper. When schema validation fails, the retry payload additionally contains \texttt{schema\_feedback}. The initial evidence dispatch may be produced deterministically when no evidence is available, without invoking the Planner LLM.

Table~\ref{tab:mechcal_prompt_mapping} summarizes the shared prompt templates used by each runtime operation. The full templates and corresponding JSON contracts are maintained in the implementation codebase at the listed
repository paths.

\begin{table*}[t]
\centering
\small
\caption{Mapping between \textsc{MechCAL} runtime operations and shared system-prompt templates.}
\label{tab:mechcal_prompt_mapping}
\begin{tabular}{>{\raggedright\arraybackslash}p{0.20\textwidth}
                >{\raggedright\arraybackslash}p{0.28\textwidth}
                >{\raggedright\arraybackslash}p{0.41\textwidth}}
\hline
\textbf{Runtime operation} &
\textbf{Repository path} &
\textbf{Prompt responsibility} \\
\hline

Agenda/Coverage Reviewer &
\path{prompts/mechanism_agenda_coverage.md} &
Identifies uncovered mechanism families and evidence gaps without producing a ranking, Top-3 prediction, confidence score, or final claim. \\

Planner route selection and update &
\path{prompts/planner_decision_compact.md} &
Selects evidence capabilities when \texttt{stage=planner\_initial} and updates the mechanism portfolio when \texttt{stage=planner\_update}. \\

Macro/Microscopic execution planning &
\path{prompts/agent_execution_plan.md} &
Converts a dispatch request and capability card into a bounded tool-execution plan. Macro and Microscopic Workers use the same template with different runtime fields. \\

Macro/Microscopic evidence reporting &
\path{prompts/agent_report.md} &
Converts typed tool results and generated artifacts into a compact, Planner-readable evidence report without ranking mechanisms. \\

Support Auditor &
\path{prompts/photophysics_arbiter.md} &
Checks evidence--claim alignment, proxy boundaries, and unsupported statements, and returns audit feedback without modifying the mechanism order. \\

\hline
\end{tabular}
\end{table*}

\subsection{Stopping Conditions}
\label{app:stopping_conditions}

\textsc{MechCAL} runs for at least \(R_{\min}=5\) rounds and at most \(R_{\max}=30\) rounds. The minimum requires the system to conduct multiple evidence-collection rounds and search for counterevidence before stopping, while the maximum bounds the runtime of each case. The evidence-only initial round counts toward \(R_{\min}\).

A round contributes a valid ranking only when it adds new evidence, the Planner produces a complete and schema-valid Top-3 from the updated Evidence Record, and both the Support Auditor and Claim Gate complete successfully. Rounds with tool failure, no new evidence, an invalid Planner output, or an incomplete Top-3 are excluded from the stability history.

The implementation uses a conservative stability test. For each valid ranking, it records the ordered mechanism labels and their corresponding claim statuses. Early stopping is permitted only when the two most recent valid rankings have exactly the same three labels, rank positions, and claim statuses. Priority values may change without affecting stability, but any label change, rank exchange, or claim-status change resets the stability condition. If this condition is not met, execution continues until it is satisfied or \(R_{\max}\) is reached.

\subsection{Tool and Runtime Settings}
\label{app:tool_runtime}

Table~\ref{tab:mechcal_internal_llm_config} reports the configuration used for internal \textsc{MechCAL} role calls. The 4800-token limit applied to the Planner, Coverage Reviewer, Support Auditor, and Mechanism Critic. Worker-side LLM planning and reporting were disabled in the reported experiments; their execution plans and evidence reports were generated deterministically.

\begin{table*}[t]
\centering
\small
\caption{LLM configuration for internal \textsc{MechCAL} role calls.}
\label{tab:mechcal_internal_llm_config}
\begin{tabular}{llccccl}
\hline
\textbf{Backbone} &
\textbf{API identifier} &
\textbf{Temperature} &
\textbf{Top-\(p\)} &
\textbf{Max tokens} &
\textbf{Timeout} &
\textbf{Reasoning effort} \\
\hline
DeepSeek-V4-Flash & \texttt{deepseek-v4-flash} & 1.0 & 1.0 & 4800 & 60 s & Not sent \\
DeepSeek-V4-Pro   & \texttt{deepseek-v4-pro}   & 1.0 & 1.0 & 4800 & Not retained & Not sent \\
GPT-5.5 High      & \texttt{gpt-5.5}           & 1.0 & 1.0 & 4800 & 180 s & High \\
\hline
\end{tabular}
\end{table*}

The current DeepSeek-V4-Pro implementation defaults to a 60-second timeout, but the timeout used by the retained historical run could not be recovered. Planner and Mechanism Critic outputs allowed at most three schema attempts, whereas the Coverage Reviewer and Support Auditor used one attempt. Transient Planner request failures allowed two additional transport retries; reviewer-side requests disabled transport retries to avoid nested retry loops.

RDKit 2026.03.2 generated three-dimensional structures using ETKDGv3 with random seed \texttt{0xA1E}. Ten conformers were generated and optimized for at most 200 force-field steps. MMFF94 was used when parameters were available, with UFF as fallback, and the lowest-energy conformer was retained. Failed embeddings were retried with random-coordinate initialization using the same seed.

\begingroup
\hbadness=2000
Amesp 2.1(dev) used aTB1 with the VSTO-3G basis and DFT-D3(BJ) correction. Ground-state calculations used \texttt{aTB1 opt force}, with fixed-geometry \texttt{aTB1 force} as fallback. Excited-state proxies used TDA-aTB1 with \texttt{excdip}. The formal runs used \texttt{max\_members=3}, \texttt{s1\_nstates=1}, and \texttt{td\_tout=1}. Molecular charge was obtained from the formal charges in the parsed SMILES, and multiplicity was fixed to one after excluding molecules with unpaired electrons. Each Amesp subprocess had a 300-second timeout.
\par
\endgroup

At most six tool dispatches were permitted per round, and Macro and Microscopic routes were executed serially within each case. With dispatch disabled at round 30, the theoretical per-case limit was \(29 \times 6=174\) calls. Amesp calculations ran without GPU acceleration on a server with two Intel Xeon Platinum 8468 processors. Each subprocess used one CPU process and 1000 MB of memory.

\section{Experimental Details and Statistical Validation}
\label{app:experimental_details}

\begin{table*}[!t]
\centering
\small

\caption{Per-case resource usage of \textsc{MechCAL}. Values are reported as mean/maximum over the 120 cases.}
\label{tab:mechcal_resource_usage}
\renewcommand{\arraystretch}{1.15}
\setlength{\tabcolsep}{10pt}
\begin{tabular}{@{}lcccc@{}}
\toprule
\textbf{Backbone} &
\textbf{Rounds} &
\textbf{Tool actions} &
\textbf{Tokens} &
\textbf{Runtime} \\
\midrule
DeepSeek-V4-Flash & 12/30 & 16/60 & 123k/220k & 2.38/9.25 min \\
DeepSeek-V4-Pro   & 7/30 & 13/60 & 130k/235k & 4.90/17.18 min \\
GPT-5.5 High      & 7/30 & 10/60 & 170k/320k & 5.09/14.60 min \\
\bottomrule
\end{tabular}

\vspace{1.25em}

\caption{Paired performance differences between \textsc{MechCAL}
and Direct LLM. Brackets report \textbf{95\% bootstrap confidence intervals}.}
\label{tab:paired_performance_differences}
\setlength{\tabcolsep}{14pt}
\begin{tabular}{@{}lcc@{}}
\toprule
\textbf{Backbone} &
\(\Delta\) \textbf{Recall@3} &
\(\Delta\) \textbf{ES-nDCG@3} \\
\midrule
DeepSeek-V4-Flash &
\(+0.199\;[+0.156,+0.212]\) &
\(+0.126\;[+0.102,+0.150]\) \\

DeepSeek-V4-Pro &
\(+0.196\;[+0.152,+0.228]\) &
\(+0.094\;[+0.068,+0.119]\) \\

GPT-5.5 High &
\(+0.161\;[+0.114,+0.207]\) &
\(+0.090\;[+0.063,+0.116]\) \\
\bottomrule
\end{tabular}
\end{table*}

\subsection{Models, Baselines, and Resource Usage}
\label{app:models_and_resources}

\begingroup
\hbadness=3000
All methods were evaluated on the same 120 cases under the
closed-book protocol defined in Section~\ref{app:inference_schema}.
The general-purpose backbones used the API-facing identifiers
\path{deepseek-v4-flash}, \path{deepseek-v4-pro}, and
\path{gpt-5.5}. Chem-R-8B used the released Hugging Face
checkpoint \path{weidawang/Chem-R-8B}. The Intern-S1 models
used the identifiers \path{intern-s1-mini}, \path{intern-s1},
and \path{intern-s1-pro}.
\par
\endgroup

All Intern-S1 models used a temperature of \(0.7\) and
top-\(p=1.0\). All other evaluated models used a temperature of
\(1.0\) and top-\(p=1.0\). GPT-5.5 High additionally used high
reasoning effort.
The specialized direct models used a maximum output length of
6,144 tokens. Individual adapted ChemGraph calls were limited
to 2,400 output tokens. The retained \textsc{MechCAL}
configuration used a 4,800-token limit per model call for all
three backbones.

Direct LLM produced one response without tool access.
Tool-augmented LLM used a ReAct-style loop with the same RDKit
and Amesp tools as \textsc{MechCAL}. CommonPrior@3 returned the
same three fixed mechanism families for every case. The
specialized models used direct inference. Adapted ChemGraph
retained its Planner--Executor--Aggregator workflow and used the
same Macro and Microscopic tools as \textsc{MechCAL}. Codex was
evaluated with GPT-5.5 High.

Tool-augmented LLM and adapted ChemGraph were each limited to
30 tool actions per case. Adapted ChemGraph was additionally
limited to 30 model calls and 200,000 total tokens per case.
\textsc{MechCAL} used a maximum of 30 evidence rounds and could
invoke one or both evidence routes in each round. Tool-specific
settings are reported in Section~\ref{app:tool_runtime}.

Table~\ref{tab:mechcal_resource_usage} reports the per-case
resource usage of \textsc{MechCAL}. Round counts include the
initial evidence-only round.

\subsection{Statistical Uncertainty}
\label{app:statistical_uncertainty}

We estimated uncertainty using paired bootstrap resampling at the case level. In each of \textbf{10,000} bootstrap replicates, 120 cases were sampled with replacement, and all compared
methods were evaluated using the same sampled case indices.
Recall@3 and ES-nDCG@3 were recomputed for each replicate.
Confidence intervals were obtained from the \textbf{2.5th and 97.5th} percentiles of the paired performance differences.

Table~\ref{tab:paired_performance_differences} reports the difference between \textsc{MechCAL} and Direct LLM under each backbone. Positive values favor \textsc{MechCAL}.

\section{Representative MechRubric JSON Examples}
\label{app:mechrubric_examples}

Listing~\ref{lst:mechrubric_json_examples} reproduces entries from the actual
machine-readable rubric. To keep the appendix compact, it includes three
mechanism families and one representative item from each evidence category.
The released JSON contains the complete criteria for all 11 families.

\begin{paperlisting}{lst:mechrubric_json_examples}{Representative entries from the machine-readable MechRubric. \textit{Note:} For conciseness, each evidence array is abbreviated to a single original example.}
{
  "support_score_scale": {"strong": 1.0, "partial": 0.5, "unsupported": 0.0},
  "labels": {
    "RIM_RIR_RIV": {
      "mechanism_meaning":
        "Restriction of intramolecular motion, rotation, or vibration that suppresses nonradiative channels.",
      "strong_evidence": [
        "Viscosity, temperature, phase-transition, aggregation, host-assembly, or solid-state data show emission increases when specific rotations, vibrations, ring flips, or torsional motions are restricted."
      ],
      "partial_evidence": [
        "The agent identifies plausible rotors or ring-flip/torsion coordinates from SMILES-only structure and explains how those motions could provide nonradiative channels while clearly stating that direct restriction evidence is missing."
      ],
      "unsupported_or_invalid": [
        "RIM is inferred only from a generic AIE pattern, aromatic rings, or the presence of phenyl groups without a case-specific motion argument."
      ]
    },
    "ICT_TICT_CT": {
      "mechanism_meaning":
        "Intramolecular charge transfer, twisted intramolecular charge transfer, or charge-transfer excited-state behavior.",
      "strong_evidence": [
        "NTO, electron-hole separation, Mulliken analysis, charge-density difference, or dipole change shows CT character."
      ],
      "partial_evidence": [
        "A structure-only orbital, electronic, torsional, or charge-separation proxy suggests CT/TICT, but no excited-state CT, solvatochromism, orbital, or dipole evidence is available."
      ],
      "unsupported_or_invalid": [
        "CT/TICT is used as a catch-all for quenching or color change without charge-separation, polarity, orbital, or twisted-state evidence."
      ]
    },
    "RACI_CI_ACCESS": {
      "mechanism_meaning":
        "Restricted access to conical intersections or conical-intersection-mediated nonradiative decay.",
      "strong_evidence": [
        "A reachable conical intersection or S1/S0 crossing is computed and linked to nonradiative decay."
      ],
      "partial_evidence": [
        "A torsion, flapping, puckering, or brightness/gap proxy suggests a possible nonradiative coordinate, but no explicit CI search, S1/S0 crossing, or nonadiabatic calculation is available."
      ],
      "unsupported_or_invalid": [
        "RACI is claimed because the molecule is flexible or nonradiative decay is possible, without a coordinate tied to CI access or internal conversion."
      ]
    }
  }
}
\end{paperlisting}

\section{Prompt Templates}
\label{app:prompt_templates}

This section collects the ten prompt specifications used during raw-case
construction. Each listing corresponds to one task referenced from
Section~\ref{app:raw_case_construction}. The prompts are presented in the
same order as the construction stages.

\lstdefinestyle{promptstyle}{
  basicstyle=\ttfamily\footnotesize,
  frame=tb,
  breaklines=true,
  breakatwhitespace=true,
  columns=fullflexible,
  keepspaces=true,
  showstringspaces=false
}

\subsection{Paper Screening and Candidate Extraction}

\begin{paperlisting}{lst:prompt_paper_screening}{Paper-screening prompt.}
[PAPER SCREENING]

Input:
  Paper metadata, parsed paper text,
  image records with caption context,
  and the mechanism vocabulary.

Task:
  Determine whether the paper is suitable
  for raw case construction.
  Recommend images that may contain
  molecular structures.

Check:
  - original experimental research or
    a molecular computational study
  - identifiable molecules
  - available structure information
  - relevant photophysical evidence

Constraints:
  Do not generate SMILES.
  Do not assume a target mechanism.
  Do not claim to inspect image pixels.

Output:
  {
    paper_verdict: pass | fail,
    failure_reason_type: ...,
    recommended_image_ids: [...],
    candidate_units: [...],
    ...
  }
\end{paperlisting}
\begin{paperlisting}{lst:prompt_candidate_screening}{Candidate-screening prompt.}
[CANDIDATE SCREENING]

Input:
  Stage 1 result, parsed paper,
  selected contact sheets, and
  the mechanism vocabulary.

Task:
  Inspect the supplied images.
  Identify concrete molecular candidates
  that can later receive one SMILES.
  Record each candidate separately.

Constraints:
  Do not generate or finalize SMILES.
  Do not use spectra, packing images,
  or unrelated molecules as structure
  evidence.
  Mark candidates without sufficient
  identity information as fail.

Output:
  {
    candidate_units: [
      {
        unit_label: ...,
        eligibility: pass | fail,
        structure_image_ids: [...],
        structure_text_sources: [...],
        stage3_risk_flags: [...],
        ...
      }
    ]
  }
\end{paperlisting}

\subsection{SMILES Proposal and Molecular Identity Confirmation}

\begin{paperlisting}{lst:prompt_smiles_proposal}{SMILES-proposal prompt.}
[SMILES PROPOSAL]

Input:
  Molecular candidate and relevant
  source information.

Task:
  Propose a provisional SMILES for
  the exact target.

Constraints:
  Do not infer a structure from
  the label alone.
  Do not substitute an analogue,
  control, precursor, product,
  or free ligand for the target.
  Return proposed_smiles: null when
  the structure is not sufficiently
  supported.

Output:
  {
    candidate_id: ...,
    molecule_label: ...,
    proposed_smiles: ... | null,
    source_basis: ...,
    uncertainty_reason: ...,
    final_decision: pass | fail,
    ...
  }
\end{paperlisting}

\begin{paperlisting}{lst:prompt_identity_review}{Molecular-identity review prompt.}
[MOLECULAR IDENTITY REVIEW]

Input:
  Candidate metadata and canonical SMILES,
  plus one comparison image showing
  the source and RDKit structures together.

Task:
  Determine whether both structures
  represent the same target molecule.

Check:
  - molecular framework and connectivity
  - substituents and heteroatoms
  - charge and stereochemistry
  - required metals, ligands,
    or other components
  - consistency with the target label
    and supplied source structure
  - possible confusion with alternative
    structures visible in the supplied image

Constraints:
  Treat the source structure as
  the identity authority.
  Do not rewrite the candidate SMILES.

Output:
  {
    structure_match_status:
      confirmed_match | mismatch | unclear,
    final_stage3_decision:
      confirmed_smiles |
      repair_smiles |
      reject,
    failure_mode: ...,
    specific_concerns: [...],
    ...
  }
\end{paperlisting}

\begin{paperlisting}{lst:prompt_smiles_repair}{SMILES-repair prompt.}
[SMILES REPAIR]

Input:
  Target information, previous proposal,
  source structure evidence, and
  the validation or identity
  failure report.

Task:
  Make one bounded correction when
  the supplied evidence supports
  a specific change.

Constraints:
  Preserve the target identity.
  Do not invent missing groups
  or switch molecules.
  Return null when the evidence
  is insufficient.

Output:
  {
    proposed_smiles: ... | null,
    repair_action:
      fixed_smiles | cannot_fix | reject,
    source_basis: ...,
    uncertainty_reason: ...,
    ...
  }
\end{paperlisting}

\subsection{Raw Case Construction}

\begin{paperlisting}{lst:prompt_reference_construction}{Reference-construction prompt.}
[REFERENCE CONSTRUCTION]

Input:
  - case identifier and locked SMILES
  - source article metadata and
    target molecule context
  - exact public input
  - fixed mechanism vocabulary and
    final synthesis label
  - MinerU-parsed source Markdown

Task:
  Construct one raw case for the
  locked target molecule.

  Extract evidence from the source
  paper and use it to assess relevant
  photophysical mechanisms.

Constraints:
  Do not change the locked SMILES.
  Do not switch to another molecule.
  Do not expose source information
  or mechanism answers in public_input.

  Use only the supplied source paper.
  Use exact continuous quotations.
  Link every mechanism assessment
  to at least one evidence identifier.

  Use only the supplied mechanism
  families for ordinary assessments.

  Assign each mechanism one status:
  supported,
  weakened_or_rejected, or
  underdetermined.
  Include one final synthesis unit.
  Use the reserved label only for the
  final synthesis unit. Do not count it
  as a mechanism family.
Output:
  One JSON object containing:
  - case_id
  - version
  - track
  - public_input
  - hidden_reference
\end{paperlisting}

\subsection{Validation, Review, and Repair}

\begin{paperlisting}{lst:prompt_deterministic_gate_repair}{Deterministic-gate repair prompt.}
[DETERMINISTIC GATE REPAIR]

Input:
  - provisional raw case
  - locked structure
  - parsed source paper
  - deterministic validation report

Task:
  Correct only the blocking issues
  reported by deterministic validation.

Constraints:
  Preserve the case identifier,
  version, track, public input,
  source article, and locked SMILES.

  Do not invent evidence, quotations,
  mechanisms, or experimental results.

  Replace an invalid quotation only
  with an exact continuous span from
  the supplied source paper.

Output:
  One complete revised raw case JSON.
\end{paperlisting}

\begin{paperlisting}{lst:prompt_independent_review}{Context-isolated model-review prompt.}
[CONTEXT-ISOLATED MODEL REVIEW]

Input:
  - structured raw case JSON
  - parsed source paper
  - source and RDKit structure
    comparison image

Task:
  Determine whether the completed raw case
  is suitable for inclusion in the benchmark.
  Evaluate it against the supplied source
  materials and structure comparison.

Check:
  - whether the source paper,
    molecular label, locked SMILES,
    and structure image refer to
    the same target molecule
  - whether each reported finding
    is supported by the paper
  - whether each mechanism
    interpretation is supported by
    the linked evidence
  - whether evidence statuses and
    mechanism roles are appropriate
  - whether relevant mechanisms
    have been adequately covered
  - whether the final synthesis
    reflects the complete evidence
  - internal consistency
  - whether evidence comes from the
    paper's own results rather than
    background citations
  - whether missing experiments are
    incorrectly treated as evidence
    against a mechanism
  - whether missing source content
    makes a claim unverifiable

Constraints:
  Use only the three supplied artifacts.
  Do not use the generation history.
  Do not regenerate the case.
  Do not use external information.

Output:
  - review decision
  - identified problems
  - required corrections
  - possible effect on scoring
  - supporting explanation

Decision criteria:
  PASS:
    The case is reliable and requires
    no correction.

  NEEDS_MINOR_FIX:
    The case contains a correctable
    problem that must be repaired.

  FAIL:
    The case cannot be made reliable
    through a minor repair.
\end{paperlisting}

\begin{paperlisting}{lst:prompt_minor_repair}{Minor-repair prompt.}
[MINOR REPAIR]

Input:
  - original raw case
  - parsed source paper
  - model review report

Task:
  Apply only the corrections required
  by the model review report.

Constraints:
  Preserve the case identifier,
  version, track, public input,
  and source article.

  Preserve evidence quotations unless
  the review requires correcting an
  inaccurate quotation or attribution.

  Use only information supported by
  the supplied source paper.

  Do not introduce unsupported
  mechanisms, evidence, quotations,
  identifiers, or numerical values.

  Do not make stylistic changes outside
  the fields identified by the review.

Output:
  One JSON object containing:
  - revised_json: the complete
    repaired raw case
  - changes: the list of corrections
\end{paperlisting}

\begin{paperlisting}{lst:prompt_repair_gate_correction}{Repair-gate correction prompt.}
[REPAIR GATE CORRECTION]

Input:
  - repaired raw case
  - parsed source paper
  - model review report
  - deterministic validation report

Task:
  Correct only the remaining blocking
  issues reported after minor repair.

Constraints:
  Preserve the case identifier,
  version, track, public input,
  source article, and locked SMILES.

  Preserve scientifically valid changes
  made during the minor repair.

  Do not add unsupported evidence,
  quotations, or mechanism conclusions.

Output:
  One JSON object containing:
  - revised_json: the complete
    corrected raw case
  - changes: the list of corrections
\end{paperlisting}

\end{document}